\documentclass[10pt,twocolumn,letterpaper]{article}
\usepackage[pagenumbers]{cvpr27/cvpr}
\usepackage{xcolor}
\usepackage{booktabs}
\usepackage{pifont}
\usepackage[inline]{enumitem}   
\usepackage{multirow}
\usepackage{microtype}  
\AtBeginDocument{\setlength{\abovecaptionskip}{.5em}}  

\definecolor{cvprblue}{rgb}{0.21,0.49,0.74}
\definecolor{qualstick}{RGB}{205,70,47}
\definecolor{qualgeom}{RGB}{222,93,222}
\definecolor{qualpose}{RGB}{35,65,201}
\usepackage[pagebackref,breaklinks,colorlinks,allcolors=cvprblue]{hyperref}

\newif\ifNOTES \NOTEStrue

\xspaceaddexceptions{\%}  

\newcommand{\method}{Ani4D\xspace}
\newcommand{\bench}{AniBench\xspace}
\newcommand{\aniact}{AniAct\xspace}   

\makeatletter
\renewcommand{\paragraph}{%
  \@startsection{paragraph}{4}%
  {\z@}{-0.5em}{-0.5em}%
  {\normalfont\normalsize\bfseries}%
}
\makeatother

\def\confName{CVPR}
\def\confYear{2027}

\title{Ani4D\@: Animatable 4D Mesh Reconstruction from Monocular Video}

\author{Angel Y. He \qquad Andrea Vedaldi \qquad Zeren Jiang\\
Visual Geometry Group, 
University of Oxford\\
{\tt\small \{angelyhe, vedaldi, zeren\}@robots.ox.ac.uk}}
\hypersetup{pdftitle={Ani4D: Animatable 4D Mesh Reconstruction from Monocular Video}}
\iftoggle{cvprfinal}{\hypersetup{pdfauthor={Angel Y. He, Andrea Vedaldi, Zeren Jiang}}}{}

\begin{document}
\twocolumn[{%
\renewcommand\twocolumn[1][]{#1}%
\maketitle
\begin{center}
\centering
\captionsetup{type=figure}
\includegraphics[width=\textwidth]{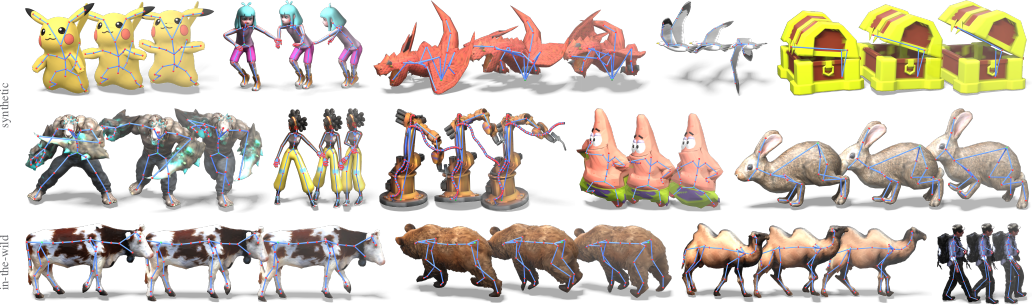}
\captionof{figure}{Given a reference video and an optional rigged 3D asset, \method reconstructs skeletal motion, producing structurally consistent animations across diverse objects and skeletons. Results span synthetic videos (top two rows) and in-the-wild videos (bottom row), with the latter using rigged assets generated from the first frame.}%
\label{fig:teaser}
\end{center}
}]

\begin{abstract}
Reconstructing animatable 3D assets from video is fundamental to 3D content creation.
Recent feed-forward video-to-4D methods efficiently reconstruct motion through vertex-based deformation, but often distort rigid parts, stretch geometry, and fuse nearby parts.
Skeletal animation offers a structured alternative, yet diverse skeleton topologies and scarce animated 3D data make learning across objects challenging.
Our key insight is that rigged image-to-3D models pretrained on large-scale static data provide generalisable geometric and articulation priors useful for video-conditioned skeletal animation.
Building on these priors, we introduce \method, which predicts posed geometry and skeletons across frames, then recovers joint transformations on the asset's kinematic tree and applies linear blend skinning to produce structurally consistent animations.
When no asset is given, an off-the-shelf generator and rigger produce one from the first frame, enabling video-only reconstruction of a rigged asset and its motion.
To overcome 4D data scarcity, we develop an agentic pipeline that curates existing animations and generates and validates new motions, yielding 15,100 clips (4,400 agent-generated). 
On both our \bench benchmark of 50 clips with unseen skeletons and four viewpoints each, and the existing MeshBench in the video-only setting, our method outperforms prior video-to-4D approaches across multiple metrics while better preserving part rigidity.
\iftoggle{cvprfinal}{Project page: \url{https://7angel4.github.io/ani-4d/}}{}
\iftoggle{cvprfinal}{}{\par\vspace{-\baselineskip}}
\end{abstract}

\section{Introduction}%
\label{sec:intro}

Motion brings 3D content to life, and the vast amount of video available online captures an almost unlimited variety of it.
This suggests learning to animate 3D assets by watching videos, particularly as static assets become increasingly easy to generate.
Current 3D generators can output detailed textured geometry~\cite{trellis,trellis2} and even skeletal rigs~\cite{anigen,rigel3d}, all from a single image prompt.
Yet these generated assets still need to be animated by hand, posing the skeleton keyframe by keyframe, which remains difficult and tedious.

Recent feed-forward video-to-4D models~\cite{actionmesh,motion324,mesh4d,helix4d} do automate animation as well, but most represent motion through vertex-based deformations.
The latter makes them fast and general, but they lack a notion of structural elements such as parts.
Because of this, these models often fail to keep a forearm rigid as the elbow bends, keep the length of a bone fixed, or separate parts after they come into contact, melding a hand to a thigh when the two touch (\cref{fig:qual}).

Skeletal animation, the standard representation of motion in graphics, avoids these failures by construction.
In each frame, the asset is posed by assigning a rigid transformation to each bone, and linear blend skinning (LBS)~\cite{lbs} carries these transformations to the mesh, so that each part moves with its bones.
The skeleton is not only a useful prior that makes well-behaved animations easier to obtain, but also a key abstraction: it represents animations compactly, makes them easy to control by artists and software, and provides semantic controls through named, meaningful parts and joints.

However, two obstacles have so far prevented the use of skeletal animation in general video-to-4D generation.
The first is \emph{arbitrary articulation}: unlike humans~\cite{smpl} or quadrupeds~\cite{smal}, arbitrary assets do not share a common skeletal template, so the space of possible poses differs from one asset to the next.
The second is \emph{data scarcity}: \emph{animated} rigged 3D assets are orders of magnitude scarcer than static ones.
Recent topology-agnostic generators~\cite{anytop,unimate,skelmo} address the first obstacle with transformers that can generate poses for any skeleton, but they still learn motion from scarce 4D data and are therefore limited by the second.

Image-to-3D models that generate \emph{rigged} assets have already overcome both obstacles in the static setting.
One such generator~\cite{anigen}, on which we build, represents an object's skeleton as a set of voxels inside the object whose latents decode to votes for joint positions, which accommodates any number of joints and any tree topology.
Learned on relatively abundant \emph{static} rigged assets, this model can infer the skeleton's structure and pose for arbitrary objects, simply by looking at an image of them.
Our key insight is that a video is a sequence of images of an object in changing poses, so a generator that interprets these frames consistently could predict the same skeleton across frames, from which its changing pose can be \emph{read}.
Our hypothesis is that this can be used to overcome the scarcity of data for learning to animate 3D rigged assets from videos:
the hardest part, knowing where the skeleton of an unseen object lies, is learned from plentiful static assets, and animated data is only used to learn how to further relate different video frames.

To realise this idea, we present \emph{\method}, a two-stage video-conditioned generator built on a pretrained rigged image-to-3D model (\cref{fig:pipeline}).
Rather than generating a static asset from one image, \method predicts the object's geometry and posed skeleton across video frames, using temporal attention to maintain consistency with the input asset and across frames.
The first stage predicts where the object's surface and skeleton lie in each frame; the second generates their detailed representations, identifies which input joints the predicted skeleton belongs to, and estimates global motion.
A deterministic read-out then recovers joint transformations on the input rig, which animate its original mesh by LBS\@.
When no asset is given, an off-the-shelf image-to-3D generator~\cite{trellis2} and rigger~\cite{skintokens} provide one from the first video frame, allowing \method to reconstruct a rigged, animatable asset and its motion from video alone (\cref{fig:teaser}, bottom).

While pretrained 3D priors reduce the need for animated training data, collected animations still remain limited in diversity. To complement these priors, we develop an agentic pipeline that curates existing rigged animations through rule-based audits and vision-language review, and generates new motions planned and keyframed by a vision-language model (VLM) on each asset's own joints. Geometric checks and a vision-language judge validate the clips and guide revisions.

\paragraph{Contributions.}

Our contributions are fourfold.
First, we introduce \method, a video-conditioned skeletal animation framework that exploits the geometric and articulation priors of a pretrained rigged image-to-3D model.
By transferring structural knowledge from large-scale static data, it generalises across diverse, unseen skeletons despite limited 4D training data, and recovers motion as joint transformations on each asset's kinematic tree, thereby constraining deformation through rigid bone transformations.
The framework also supports reconstruction of a rigged, animatable asset and its skeletal motion from video alone.
Second, we develop an agentic data generation pipeline that curates existing rigged assets and automatically generates and validates motions on their native skeletons, producing 4,400 clips that form our \emph{\aniact} dataset.
Together with 10,700 collected clips, this yields 15,100 animation clips rendered from 16 viewpoints.
Third, we introduce \bench, a benchmark of 50 clips evaluating generalisation to unseen skeletons from four viewpoints.
Fourth, we demonstrate state-of-the-art performance on \bench with and without ground-truth assets, and on MeshBench~\cite{mesh4d} in the video-only setting.
\section{Related work}%
\label{sec:related}

\paragraph{Video-to-4D generation.}
Most video-to-4D methods represent motion by deforming vertices, points or Gaussians.
Early optimisation-based approaches fit dynamic 3D representations to videos, often under generative guidance~\cite{consistent4d,dreamgaussian4d,fourdgen,stag4d,sc4d,dreammesh4d,animate3d}, while recent feed-forward methods generate Gaussians~\cite{l4gm,gvfdiffusion}, independent shapes~\cite{shapegen4d,sculpt4d,morphos}, or mesh deformations~\cite{driveanymesh,actionmesh,motion324,mesh4d}.
Among the latter, ActionMesh~\cite{actionmesh} extends pretrained 3D diffusion to temporal mesh generation, Motion 3-to-4~\cite{motion324} predicts vertex trajectories, and Mesh4D~\cite{mesh4d} decodes deformations from a sequence-level latent.
Several methods exploit pretrained 3D generators~\cite{sculpt4d,morphos,helix4d}, with Helix4D~\cite{helix4d} using the windowed, first-frame-anchored temporal attention that we adopt.
However, these representations lack explicit skeletal constraints, allowing rigid parts to deform and nearby parts to merge.
BLARM~\cite{blarm} uses rigid motion primitives and skinning weights but no explicit skeleton.
In contrast, \method recovers motion on the asset's kinematic tree, constraining deformation through rigid bone transformations.

\paragraph{Rigging.}
Automatic rigging predicts skeletons and skinning weights for static meshes, progressing from template-based approaches~\cite{pinocchio} to learned methods trained on large collections of rigged assets~\cite{rignet,magicarticulate,unirig,riganything,anymate,makeitanimatable,humanrig,armo,puppeteer,skintokens}.
More recently, AniGen~\cite{anigen} and Rigel3D~\cite{rigel3d} jointly generate geometry and rigging from a single image, while RigMo~\cite{rigmo} learns rigging and motion from mesh sequences.
Although these methods infer articulation across diverse objects, none learns to recover motion from video.
\method instead exploits the structural prior of a pretrained rigged generator to predict posed skeletons across video frames, enabling motion recovery on arbitrary input rigs.

\paragraph{Skeletal animation generation.}
Most skeletal motion generators target fixed skeletons, typically humans~\cite{humanml3d,mdm} or specific animal categories~\cite{omnimotiongpt,animo}.
Recent methods generalise motion generation across diverse shapes and skeletal topologies~\cite{anytop,tapmo,unimate}, but primarily address text-conditioned or unconditional animation rather than video-driven reconstruction.
Closer to our task, SkelMo~\cite{skelmo} generates joint positions from video using diffusion over per-joint tokens, followed by inverse kinematics.
Other approaches optimise skeletal motion under video guidance~\cite{puppeteer,akd,animimic}, jointly generate video and poses~\cite{animax}, or recover joint rotations on given skeletons~\cite{mocapanything,mocapanything2}.
Unlike methods that learn motion primarily from animated 3D data or video priors, \method exploits articulation knowledge learned from abundant static rigged assets.
Rather than directly generating per-joint motion parameters, it predicts posed skeletons as joint-identified voxels and recovers the input rig's motion from them.

\paragraph{Agentic data generation.}
Language and vision-language models have been used to construct articulated 3D assets~\cite{articulateanything,real2code,articraft}, generate animations~\cite{motionagent,logomotion,artimo}, and evaluate generated content~\cite{gpteval3d,atom,videophy}.
However, existing animated 3D datasets are largely curated from available animations~\cite{truebones,deformingthings4d}, whose motions are often limited to common locomotion and idle cycles.
To address this, our agentic pipeline generates new semantic actions on existing rigs, using geometric checks and vision-language evaluation to validate the resulting animations.

\section{Method}%
\label{sec:method}

\begin{figure*}[t]
\centering
\includegraphics[width=0.983\textwidth]{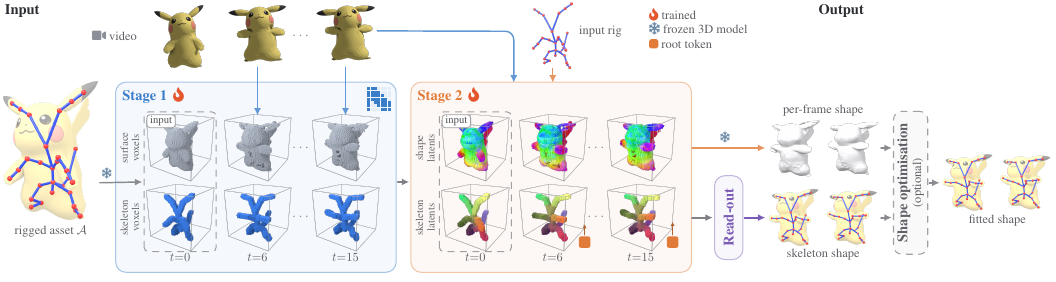}
\caption{\textbf{Overview of \method.} Both stages build on a pretrained rigged image-to-3D model~\cite{anigen}, with temporal attention to neighbouring frames and frame~0 (the input asset). 
Stage~1 generates per-frame surface (top) and skeleton (bottom) voxels, and stage~2 fills them with latents, joint identities and a root token per frame, giving each frame a \emph{per-frame shape} (top) and a \emph{posed skeleton}. 
From the posed skeleton, a deterministic read-out (\cref{fig:readout}) recovers joint transformations on the input rig to pose its mesh by LBS (\emph{skeleton shape}, bottom); optional shape optimisation (\cref{sec:shapeopt}) refines this pose towards the per-frame shapes.}%
\label{fig:pipeline}
\end{figure*}

We first formulate the task of video-conditioned skeletal animation (\cref{sec:problem}) and introduce AniGen's pretrained rigged image-to-3D model (\cref{sec:anigen}), on which \method builds.
Leveraging its geometric and articulation priors, \method generates posed geometry and skeletons across video frames, then recovers the input rig's motion from them. This transfers structural knowledge learned from abundant static assets while learning motion from limited animated data.
The model retains AniGen's two-stage architecture, initialised from its pretrained flows and adapted to video through temporal attention anchored to the input asset at frame~0 (\cref{fig:pipeline}).
Stage~1 predicts each frame's surface and skeleton voxels (\cref{sec:stage1}), which stage~2 fills with structured latents, joint identities and a root token for global motion (\cref{sec:stage2}).
A deterministic read-out then recovers joint transformations on the input rig, posing its mesh by LBS (\cref{sec:readout}).
When no asset is given, we generate one from the first video frame (\cref{sec:free}).
Training details for both stages are in \cref{sup:training}.

\subsection{Problem formulation}%
\label{sec:problem}

Our goal is to animate a rigged 3D asset to follow the motion shown in a video. 
Formally, the input is a video $\mathcal{I}=\{I_t\}_{t=0}^{T-1}$ of $T$ RGB frames showing how the object should move and, optionally, a rigged asset $\mathcal{A}$ giving the object's shape and skeleton in its \emph{initial pose}, as seen in the first frame $I_0$ (which may differ from the \emph{rest pose}, \ie, the T-pose in which it was rigged); when no asset is given, one is generated from $I_0$ (\cref{sec:free}).
The output is a sequence of meshes $\mathcal{M}_t$, 
each with its posed skeleton $\mathcal{S}_t$.
We cast the problem as learning a model $\Phi$ that maps the input to this sequence:
\begin{equation}
  \Phi:\;(\mathcal{I},\mathcal{A})\;\mapsto\;\{(\mathcal{M}_t,\mathcal{S}_t)\}_{t=0}^{T-1},
  \label{eq:problem}
\end{equation}
where each mesh $\mathcal{M}_t$ should match the object as seen in frame $I_t$.


The rigged asset $\mathcal{A}=(M,S,W)$ comprises:
a mesh $M$ with $N$ vertices $\mathbf{v}_i$;
the skeleton $S$ with $J$ joints at initial positions $\mathbf{p}_j$ and parent indices $\pi(j)$ (joint~1 being the root), and skinning weights $W\in\mathbb{R}^{N\times J}$. 
The pose $\theta_t=(\Delta_t,R_{t,1},\dots,R_{t,J})$ consists of a root translation $\Delta_t\in\mathbb{R}^3$ and the rotation $R_{t,j}\in SO(3)$ of each joint relative to its parent and initial pose.
At frame~0, $\theta_0$ is the initial pose, with $\Delta_0=\mathbf{0}$, $R_{0,j}=\mathbf{I}$.
Composing joint transformations along the kinematic tree poses the mesh and skeleton by LBS~\cite{lbs}, yielding $\mathcal{M}_t$ and $\mathcal{S}_t$ with $\mathcal{M}_0=M$ and $\mathcal{S}_0=S$ (\cref{sup:lbs}). 
Because the animation drives the asset's own skeleton and skinning weights, it can be edited, retargeted and played back like a hand-made one.


\subsection{Background: a rigged image-to-3D prior}%
\label{sec:anigen}

AniGen~\cite{anigen} generates a rigged asset comprising a mesh, skeleton and skinning weights from a single image.
It represents the asset in a normalised bounding cube, 
discretised into a $64^3$ voxel grid, and generates it in two stages:
\begin{enumerate*}[label=(\roman*)]
    \item a \emph{sparse-structure} (SS) flow generates shape and skeleton latent grids in two coupled transformer streams, which a frozen autoencoder decodes into occupied \emph{surface voxels} and \emph{skeleton voxels};
    \item a \emph{structured-latent} (SLAT) flow generates \emph{shape} and \emph{skinning} latents on surface voxels and \emph{skeleton} latents on skeleton voxels, using three coupled streams. The skeleton latents decode into votes for joint positions.
\end{enumerate*}
Both stages use rectified flow matching~\cite{rectflow,flowmatching}, conditioned on DINOv2 ViT-L/14~\cite{dinov2} image tokens through cross-attention.
Given data $x_0$, noise $\epsilon$ and flow time $s\in[0,1]$, the network $v_\phi$ predicts the velocity $\epsilon-x_0$ from $x_s=(1-s)x_0+s\epsilon$, minimising $\mathcal{L}_{\text{flow}}=\mathbb{E}_{s,\epsilon}\lVert v_\phi(x_s,s,y)-(\epsilon-x_0)\rVert^2$, where $y$ denotes the image tokens.
%

\subsection{Stage 1: temporal SS flow matching}%
\label{sec:stage1}

Stage~1 predicts the occupied surface and skeleton voxels of each video frame, providing the spatial structure for stage~2.
To preserve the pretrained model's representation, each frame is voxelised in its own bounding cube defined by the posed object, keeping it within the prior's training distribution; a root token in stage~2 restores global position.
The frames are stacked along the batch axis, with self-attention in both streams allowing frame $t$ to attend to all tokens in $\mathcal{N}(t)=\{t':|t-t'|\le 2\}\cup\{0\}$ (the mask in \cref{fig:pipeline}).
Frame~0 contains the input asset, encoded by the frozen encoder and neither noised nor scored, providing a fixed anchor for its identity and initial pose.
Rotary frame-index encoding~\cite{rope} distinguishes frames without altering within-frame attention, preserving the pretrained model's behaviour. 
This window-and-anchor attention pattern is inspired by Helix4D~\cite{helix4d}.

\subsection{Stage 2: temporal SLAT flow matching}%
\label{sec:stage2}

Stage~2 fills stage~1's voxels with shape, skinning and skeleton latents, using the same temporal attention in all three streams and the input asset's latents at frame~0.
We train the self-attention layers, the entire skeleton stream and the new layers for joint-identity and root-token prediction described below. 
Each frame yields two outputs: a \emph{posed skeleton}, whose joints are recovered from the skeleton latents, and a \emph{per-frame shape}, which can be decoded into a mesh for shape optimisation (\cref{sec:shapeopt}).
To establish joint correspondences with the input rig and capture global motion, we additionally generate joint identities that associate skeleton voxels with input joints, and a root token that encodes global motion (\cref{fig:pipeline}).

\begin{figure*}[t]
\centering
\includegraphics[width=\textwidth]{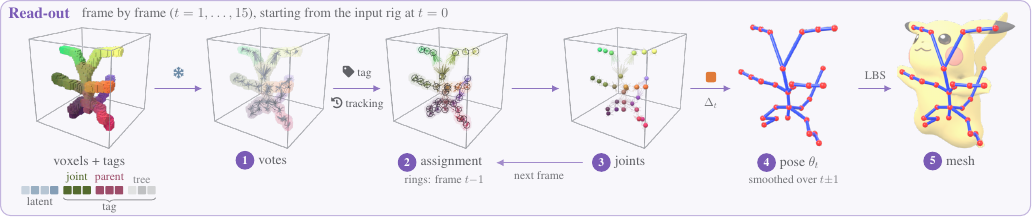}
\caption{\textbf{Temporal skeletal pose read-out} illustrated at frame $t=15$ of \cref{fig:pipeline}, proceeding sequentially from the input rig at $t=0$ (bottom left: a voxel's joint identity tag). 
\textbf{(1)}~The frozen skeleton decoder produces a joint-position vote from each voxel.
\textbf{(2)}~Joint identity tags and temporal tracking from the previous frame's skeleton (rings) 
assign votes to input joints.
\textbf{(3)}~Confidence-weighted votes determine joint positions, while the root token's $\Delta_t$ places the skeleton in the asset's coordinate frame; these joints are then tracked into the next frame.
\textbf{(4)}~Joint rotations are recovered in closed form with temporal smoothing and
\textbf{(5)}~applied to the input mesh by LBS.}%
\label{fig:readout}
\end{figure*}

\paragraph{Joint identity.}
Each skeleton voxel carries, besides its skeleton latent, a 9-dimensional joint identity (\cref{fig:readout}, bottom-left): the joint's and its parent's positions in frame~0, and its place in the kinematic tree (pre-order entry and exit indices, depth).
The identity is generated alongside the latents and shared by all voxels belonging to the same joint across frames, allowing each voxel to identify its input joint regardless of motion.
The skeleton stream receives one token per input joint containing the same nine values, to which it cross-attends after every block through a zero-initialised layer (\cref{sup:arch}).

\paragraph{Root token.}
Since each frame is voxelised in its own bounding cube, the voxels do not encode the object's global position.
A root token in the skeleton stream therefore represents each frame's root translation $\Delta_t$ relative to frame~0 and its rotation in 6D form~\cite{zhou6d}.
To accommodate translations spanning orders of magnitude, each axis $a$ is encoded as
\begin{equation}
  \tau_{t,a} \;=\; \operatorname{asinh}\!\big(\Delta_{t,a}/\sigma_a\big),
  \label{eq:roottoken}
\end{equation}
which is linear for small translations and logarithmic for large ones, where $\sigma_a$ is the root's RMS travel along axis $a$ in training.
The root token attends to its frame's image and is generated alongside the latents.

\subsection{Pose read-out}%
\label{sec:readout}
At test time, each frame's posed skeleton is converted into a pose of the input rig in five deterministic steps, without optimisation (\cref{fig:readout}; details in \cref{sup:readout}).
\begin{enumerate*}[label=\textbf{(\arabic*)}]
    \item \textbf{Votes:} The frozen skeleton decoder maps each skeleton voxel to a confidence-weighted vote for its joint's position in the frame's cube.
    \item \textbf{Assignment:} Each vote is assigned to an input joint using a weighted combination of joint identity (its \emph{tag}) and proximity to the joint tracked from the previous frame, 
    starting from the input skeleton at frame~0. Tags provide reliable identity but can confuse nearby joints, while tracking alone can drift; combining them improves stability (\cref{sup:ablreadout}).
    \item \textbf{Joints:} Each joint is the confidence-weighted mean of its votes. The skeleton is scaled to the input asset using decoded and initial bone lengths, then positioned by the root token's translation.
    \item \textbf{Pose:} Joint rotations are recovered top-down by aligning, for each child $c$ of joint~$j$, the initial bone vector $r_c=\mathbf{p}_c-\mathbf{p}_j$ with the corresponding bone vector $b_{t,c}$ derived from the joints in step~3, rescaled to the initial length and expressed in the frame of $j$'s parent:
\end{enumerate*}
\begin{align}
  \nonumber
  R_{t,j} = \operatorname*{arg\,min}_{R\in SO(3)} \; & \sum_c \omega_{t,c}\lVert R\,r_c - b_{t,c}\rVert^2
  + \eta^2\lVert R-\mathbf{I}\rVert_F^2 \\
  & + \beta^2 \textstyle\sum_{t'=t\pm1} \lVert R-R_{t',j}\rVert_F^2 .
\label{eq:fit}
\end{align}
The bone weight $\omega_{t,c}$ discounts bones with implausible decoded lengths; the second term, weighted by $\eta^2$, favours the initial pose where rotations are ambiguous (\eg, axial twists and leaf joints); and the last, weighted by $\beta^2$, encourages temporal smoothness. Given neighbouring rotations, the minimiser has a closed-form solution (\cref{sup:readout}); frame~0 retains the initial pose.
\begin{enumerate*}[label=\textbf{(\arabic*)},start=5]
    \item \textbf{Mesh:} The recovered transformations pose the input mesh by LBS with its original skinning weights. 
\end{enumerate*}

\paragraph{Optional shape optimisation.}%
\label{sec:shapeopt}
Joint positions cannot determine all rotations: twisting a bone about its axis or rotating a leaf joint leaves joint positions unchanged, so the read-out keeps these rotations near the initial pose.
The per-frame shapes provide complementary orientation cues, but are coarse and lack temporal correspondence, so our primary output remains the input mesh driven by the posed skeleton (the skeleton shape in \cref{fig:pipeline}).
We thus optionally refine the read-out's rotations to align the skeleton shape with the per-frame shapes using a truncated two-sided Chamfer distance, regularised towards the read-out and over time (\cref{sup:shapeopt}).

\subsection{Video-only 4D reconstruction}%
\label{sec:free}
When only a video is given, we generate a rigged asset from its first frame using off-the-shelf models: TRELLIS.2~\cite{trellis2} for the mesh, and SkinTokens~\cite{skintokens} for its skeleton and skinning weights.
We select the best of six candidates by first-frame silhouette overlap, 
then animate it with \method as a given asset (see~\cref{fig:wild} for examples).
The pipeline supports any generator and rigger; our chosen models produce more accurate initial assets, and thus animations, than AniGen~\cite{anigen}, the pretrained model underlying our prior (\cref{sup:free}).
\section{Agentic data generation}%
\label{sec:data}

\begin{figure*}[t]
\centering
\includegraphics[width=0.96\textwidth]{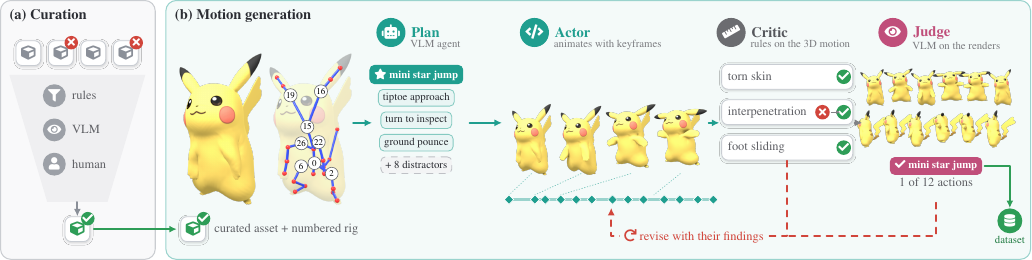}
\caption{\textbf{Agentic data generation.}
(a)~Rule-based checks, VLM review and human inspection curate collected animations (\cref{sec:data:curation}).
(b)~Given an asset's render and numbered skeleton, a VLM plans actions and generates keyframed joint rotations (\cref{sec:data:agent}).
A geometric critic checks the resulting animation in 3D, while a VLM judge identifies the intended action among 12 candidates. Failed clips are revised using their feedback (here, interpenetration).}%
\label{fig:agent}
\end{figure*}

Rigged, animated 3D assets are scarce, and the ones that exist are noisy and dominated by a few motions.
We thus build our dataset with two agentic pipelines (\cref{fig:agent}): curating animated assets and generating new motion on their rigs.

\subsection{Agentic curation}%
\label{sec:data:curation}

We collect animations from Truebones Zoo~\cite{truebones}, which has high-quality animal rigs but limited diversity, and Objaverse and Objaverse-XL~\cite{objaverse,objaversexl}, which offer broader coverage but noisier assets. Curation proceeds in three steps (\cref{fig:agent}a).
\begin{enumerate*}[\textbf{(\arabic*)}]
    \item \textbf{Rule-based audits} remove clips with defective textures, insufficient frames, rigs that fail to reproduce the animation, static or implausibly fast motion, failed renders or degenerate rigs.
    \item \textbf{Vision-language review} involves Gemini~3.8 Flash~\cite{gemini38flash} to flag poor appearance, broken animation and unclear subjects from the remaining clips. 
    \item \textbf{Human review} checks borderline clips and repairs recoverable defects such as a texture linked to the wrong material.
\end{enumerate*}
Eventually, of 85,872 candidate clips, 10,700 are kept (\cref{sup:data}).

\subsection{Agentic motion generation}%
\label{sec:data:agent}

Collected motion is mostly walk, run and idle cycles, leaving varied actions and extreme poses under-represented.
We therefore generate new motion on existing rigs in an actor-critic loop with a separate judge, in five steps (\cref{fig:agent}b).

\noindent\textbf{(1)~Plan.} A VLM~\cite{gemini38flash} receives a render of the asset in its initial pose, a three-view diagram of its skeleton whose numbered joints let each visible part be matched to its joint, and a joint table (\cref{sup:agent}).
It infers the body plan and proposes four diverse actions, plus eight distractors: plausible actions never animated, serving only as wrong options for the judge.

\noindent\textbf{(2)~Actor.} For each action, the 
VLM sets 4 to 24 keyframes, giving each moving joint's rotation as angles about the world axes, with which every joint frame is aligned in the initial pose; frames in between are interpolated on quaternions.

\noindent\textbf{(3)~Critic.} A geometric critic poses the mesh by LBS with the clip's rotations and checks it in 3D for torn skin (over-stretched edges or faces), interpenetration between parts that are three or more bones apart, and foot sliding. 

\noindent\textbf{(4)~Judge.}
The critic detects geometric defects but cannot assess whether a clip depicts its intended action.
A separate VLM judge~\cite{gemini38flash} sees the initial-pose render and a contact sheet of 10 frames from front and side views, but is not told the intended action.
It must identify the action among 12 labels: the clip's own action, the asset's three other planned actions and eight distractors.
A correct choice indicates that the clip depicts its intended action rather than another plausible one (1 in 12 by chance).
The judge also rates physical plausibility, naturalness, anatomy and confidence in its prediction on a 1--5 scale; a clip is accepted only if the action is correctly identified and all scores are at least 3.

\noindent\textbf{(5)~Revision.}
Two defects are first repaired automatically: foot sliding, by shifting the body in each frame to keep ground contacts fixed, and interpenetration, when it is the only defect, by rotating the offending limb at one joint just enough to clear the body.
Clips that still fail the critic or judge are returned to the actor with feedback for up to two revision rounds, then discarded if they continue to fail.

Our resulting agentic dataset, \emph{\aniact}, holds 4,400 clips on 1,831 assets; because the actor sets only joint rotations, every clip keeps its asset's skeleton and skinning.

\section{Experiments}%
\label{sec:exp}

\begin{table*}[t]
\caption{\textbf{Comparison on \bench.}
Results are averaged over clips and viewpoints, with (a) ground-truth first-frame assets and (b)~video-only input using assets from TRELLIS.2~\cite{trellis2} and SkinTokens~\cite{skintokens}.
Skeletal methods additionally receive the rig.
Bold and underline mark the best and second-best per group.
$^\ast$Sculpt4D generates a new mesh per frame, so CD-M, MPJPE and appearance are undefined.}%
\label{tab:main}
\centering\footnotesize
\setlength{\tabcolsep}{5.5pt}
\begin{tabular}{l cccc ccccc}
\toprule
& \multicolumn{4}{c}{geometry, motion and joints} & \multicolumn{5}{c}{appearance from four views} \\
\cmidrule(lr){2-5}\cmidrule(lr){6-10}
& CD-3D$\downarrow$ & CD-4D$\downarrow$ & CD-M$\downarrow$ & MPJPE$\downarrow$ & PSNR$\uparrow$ & SSIM$\uparrow$
& LPIPS$\downarrow$ & CLIP$\uparrow$ & FVD$\downarrow$ \\
\midrule
\multicolumn{10}{l}{\emph{(a)~ground-truth first-frame mesh and rig}} \\
ActionMesh~\cite{actionmesh}   & 0.0271 & 0.0620 & 0.1304 & 0.0516 & 18.83 & 0.9038 & 0.0836 & 0.9775 & 381.9 \\
Motion 3-to-4~\cite{motion324} & 0.0307 & 0.0666 & 0.1363 & 0.0569 & 18.74 & 0.9031 & 0.0869 & 0.9732 & 439.8 \\
Mesh4D~\cite{mesh4d}           & 0.0337 & 0.0594 & 0.1377 & 0.0527 & 17.34 & 0.8853 & 0.1029 & 0.9691 & 592.2 \\
SkelMo~\cite{skelmo}           & 0.0324 & 0.0616 & 0.1380 & 0.0565 & 18.34 & 0.8958 & 0.0900 & 0.9747 & 491.4 \\
\midrule
\textbf{\method (feed-forward)} & \underline{0.0226} & \underline{0.0408} & \underline{0.0928} & \underline{0.0364} & \underline{19.48} & \underline{0.9060} & \underline{0.0758} & \underline{0.9801} & \underline{365.1} \\
\textbf{\method + shape optimisation} & \textbf{0.0198} & \textbf{0.0378} & \textbf{0.0864} & \textbf{0.0355} & \textbf{19.75} & \textbf{0.9088} & \textbf{0.0711} & \textbf{0.9823} & \textbf{333.6} \\
\midrule
\multicolumn{10}{l}{\emph{(b)~first-frame mesh from TRELLIS.2~\cite{trellis2} and rig from SkinTokens~\cite{skintokens}}} \\
ActionMesh~\cite{actionmesh}   & 0.0552 & 0.0886 & 0.1592 & 0.0613 & 15.28 & 0.8640 & 0.1501 & \textbf{0.9395} & \textbf{768.0} \\
Motion 3-to-4~\cite{motion324} & 0.0588 & 0.0926 & 0.1653 & 0.0638 & 15.22 & 0.8626 & 0.1530 & 0.9324 & 859.2 \\
Mesh4D~\cite{mesh4d}           & 0.0587 & 0.0858 & 0.1684 & 0.0594 & 15.15 & 0.8595 & 0.1545 & 0.9341 & 916.9 \\
SkelMo~\cite{skelmo}           & 0.0621 & 0.1056 & 0.2026 & 0.0794 & 14.91 & 0.8575 & 0.1596 & 0.9340 & 901.8 \\
Sculpt4D$^\ast$~\cite{sculpt4d} & 0.0634 & 0.1228 & --- & --- & --- & --- & --- & --- & --- \\
\midrule
\textbf{\method (feed-forward)} & \underline{0.0532} & \underline{0.0764} & \underline{0.1422} & \underline{0.0513} & \underline{15.55} & \underline{0.8653} & \underline{0.1469} & 0.9381 & 819.9 \\
\textbf{\method + shape optimisation} & \textbf{0.0517} & \textbf{0.0736} & \textbf{0.1354} & \textbf{0.0502} & \textbf{15.67} & \textbf{0.8666} & \textbf{0.1451} & \underline{0.9394} & \underline{810.4} \\
\bottomrule
\end{tabular}
\end{table*}
\begin{figure*}[t]
\centering
\includegraphics[width=0.96\textwidth]{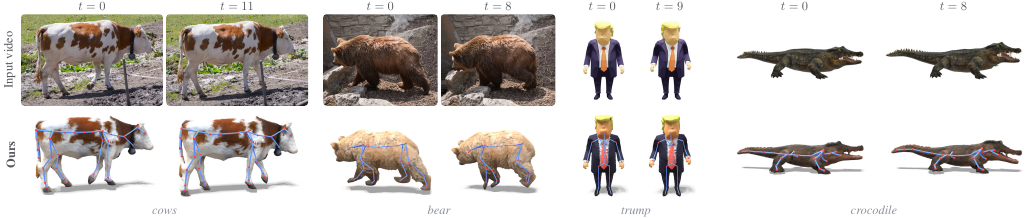}
\caption{\textbf{Video-only 4D reconstruction} on in-the-wild videos from DAVIS~\cite{davis} (left half) and Consistent4D~\cite{consistent4d} (right half). TRELLIS.2~\cite{trellis2} and SkinTokens~\cite{skintokens} generate a rigged asset from the first frame, which \method animates to follow the video. Outputs are shown from the input view at $t=0$ and a later frame.}
\label{fig:wild}
\end{figure*}


\paragraph{Data and benchmark.}
Our dataset contains 15,100 rigged animation clips: 10,700 collected clips (\cref{sec:data:curation}) and 4,400 generated by \aniact (\cref{sec:data:agent}), all rendered from 16 viewpoints.
For evaluation, \bench comprises 50 held-out clips (8 from Truebones Zoo, 29 from Objaverse and 13 from Objaverse-XL) with skeletons unseen in training, each evaluated over 16 frames from four viewpoints, yielding 200 input videos (see \cref{sup:bench} for details).

\paragraph{Metrics.} We use ActionBench's code~\cite{actionmesh} for variants of Chamfer distance (CD): \textbf{CD-3D} aligns each frame separately and measures per-frame shape, \textbf{CD-4D} aligns only the first frame, thus also measures where the shape goes, and \textbf{CD-M} follows points fixed on the first frame and measures motion.
\textbf{MPJPE} (mean per-joint position error), as in SkelMo~\cite{skelmo}, fits the true rig to each output mesh and compares joint positions.
For appearance, as in Mesh4D~\cite{mesh4d}, we render each output in the input's colours from four cameras and compare it with the ground truth by PSNR, SSIM~\cite{ssim}, LPIPS~\cite{lpips}, CLIP similarity~\cite{clip} and FVD~\cite{fvd}.
Details are in \cref{sup:metrics}.

\paragraph{Baselines.}
We compare with three vertex-based methods: ActionMesh~\cite{actionmesh} in its mesh-conditioned mode, Motion 3-to-4~\cite{motion324} and Mesh4D~\cite{mesh4d}, all using the same first-frame mesh and video frames as \method.
We also evaluate SkelMo~\cite{skelmo} on the same rigged assets and, in the video-only setting, Sculpt4D~\cite{sculpt4d}, which requires no input mesh and generates a new one per frame.
See~\cref{sup:baselines} for more details. 


\subsection{Results}%
\label{sec:exp:main}

\begin{figure*}[t]
\centering
\includegraphics[width=0.88\textwidth]{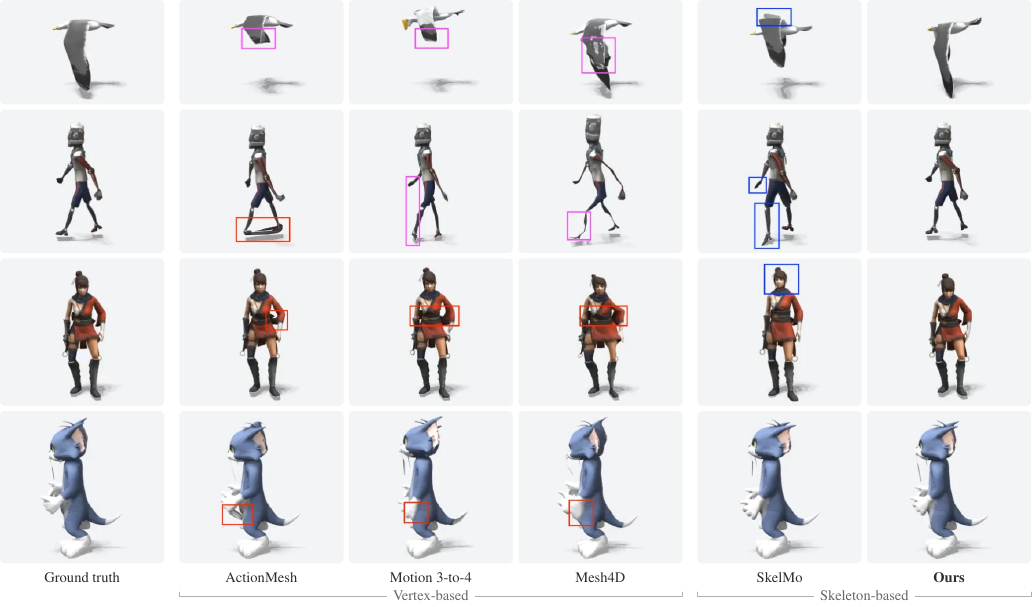}
\caption{\textbf{Qualitative comparison on \bench.}
Each row shows one frame from the input viewpoint.
Coloured boxes highlight \textcolor{qualstick}{\textbf{vertex sticking}} (nearby parts moving together), \textcolor{qualgeom}{\textbf{geometric distortion}} (deformed rigid parts) and \textcolor{qualpose}{\textbf{pose errors}} (incorrect articulation of the input~rig).}%
\label{fig:qual}
\end{figure*}

\textbf{With ground-truth assets.} 
\Cref{tab:main}a shows that, given the ground-truth first-frame mesh and rig, \method outperforms all baselines across geometry, motion, joint accuracy and appearance metrics. Among the baselines, Mesh4D best tracks where the shape goes (CD-4D), potentially benefiting from its pretrained 3D shape prior~\cite{hunyuan3d21}, explicit deformation modelling and skeleton-guided training. ActionMesh, meanwhile, leads the baselines on every other metric, including appearance, possibly aided by its pretrained TripoSG~\cite{triposg} shape prior. In contrast to these vertex-based methods, \method exploits pretrained priors over both geometry and articulation, recovering motion as joint transformations rather than high-dimensional vertex deformations. 
This distinction is evident in~\cref{fig:qual}: vertex-based methods often bend rigid parts, stretch surfaces at part boundaries and drag nearby parts together, whereas \method better preserves part rigidity through skeletal constraints. SkelMo also preserves articulated structure but often predicts inaccurate poses, potentially due to its lack of a pretrained 3D generative prior, whose importance we examine in \cref{tab:ablation}. 
Furthermore, \cref{fig:transl} in \cref{sup:transl} shows that ActionMesh and Motion 3-to-4 struggle with global object motion, which \method explicitly models through its root token rather than vertex trajectories.

Shape optimisation further improves every metric, particularly per-frame geometry (CD-3D drops by $12\%$), while joint accuracy changes little (MPJPE drops by $2\%$). This suggests that per-frame shapes provide complementary cues to refine part orientations left ambiguous by joint positions alone, enabling optional pose refinement while the skeleton-driven input mesh remains the primary reconstruction.

\paragraph{With video-only input.}
\Cref{tab:main}b evaluates reconstruction without ground-truth 3D assets, using a rigged asset generated from the first video frame.
Despite substantial performance degradation across all methods, \method with shape optimisation achieves the lowest Chamfer errors and MPJPE and the best PSNR, SSIM and LPIPS, ranking second on CLIP and FVD.
On MeshBench~\cite{mesh4d}, it likewise achieves the best CD-4D, CD-M and MPJPE, 
with shape optimisation also yielding the best CD-3D (\cref{tab:meshbench}).
These results demonstrate robust reconstruction across datasets despite imperfect initial assets.
Shape optimisation improves accuracy less than with ground-truth assets, as refining skeletal poses cannot fully correct errors in the initial geometry and rigging.
ActionMesh nevertheless leads in CLIP similarity and FVD on \bench, suggesting that flexible vertex-based deformation may better match visual appearance despite less accurate geometry and motion.
Finally, \cref{fig:wild} demonstrates structurally consistent animations from in-the-wild videos.

\begin{table}[t]
\caption{\textbf{Video-only comparison on MeshBench}~\cite{mesh4d} over 6 frames, 
using the same first-frame setup as \cref{tab:main}b. Results are averaged over 50 clips (MPJPE over 37 with skeletons). Bold and underline mark the best and second-best.}
\label{tab:meshbench}
\centering\footnotesize
\setlength{\tabcolsep}{3.5pt}
\begin{tabular*}{\linewidth}{@{\extracolsep{\fill}} l cccc}
\toprule
& CD-3D$\downarrow$ & CD-4D$\downarrow$ & CD-M$\downarrow$ & MPJPE$\downarrow$ \\
\midrule
ActionMesh~\cite{actionmesh} & \underline{0.0597} & 0.1149 & 0.2000 & 0.0564 \\
Motion 3-to-4~\cite{motion324} & 0.0612 & 0.1179 & 0.1981 & 0.0573 \\
Mesh4D~\cite{mesh4d} & 0.0639 & 0.1136 & 0.2113 & 0.0554 \\
SkelMo~\cite{skelmo} & 0.0659 & 0.1216 & 0.2188 & 0.0631 \\
Sculpt4D~\cite{sculpt4d} & 0.0666 & 0.1427 & --- & --- \\
\textbf{\method (feed-forward)} & 0.0603 & \underline{0.1122} & \underline{0.1963} & \underline{0.0528} \\
\textbf{\method + shape optimisation} & \textbf{0.0592} & \textbf{0.1105} & \textbf{0.1916} & \textbf{0.0510} \\
\bottomrule
\end{tabular*}
\end{table}

\begin{table}[t]
\caption{\textbf{Ablations on \bench.}
$\Delta$ is \aniact's relative change on each third of the clips, ordered by joint motion.}%
\label{tab:ablation}
\centering\footnotesize
\setlength{\tabcolsep}{2.4pt}
\begin{tabular}{lcccc}
\toprule
& CD-3D & CD-4D & CD-M & MPJPE \\
\midrule
\multicolumn{5}{l}{\emph{pretrained prior 
}} \\
random initialisation            & 0.0457 & 0.1274 & 0.2925 & 0.1018 \\
pretrained initialisation        & \textbf{0.0267} & \textbf{0.0892} & \textbf{0.1966} & \textbf{0.0734} \\
\midrule
\multicolumn{5}{l}{\emph{AniAct 
}} \\
without \aniact             & 0.0230 & 0.0430 & 0.0971 & 0.0375 \\
+ \aniact                        & \textbf{0.0226} & \textbf{0.0408} & \textbf{0.0928} & \textbf{0.0364} \\
\quad $\Delta$, least-moving & $+1.0\%$ & $+1.4\%$ & $+2.1\%$ & $+1.7\%$ \\
\quad $\Delta$, middle     & $\mathbf{-5.1\%}$ & $\mathbf{-8.7\%}$ & $\mathbf{-9.8\%}$ & $\mathbf{-3.9\%}$ \\
\quad $\Delta$, most-moving & $-0.4\%$ & $-5.0\%$ & $-3.2\%$ & $-3.2\%$ \\
\bottomrule
\end{tabular}
\vspace*{-.5em}
\end{table}

\paragraph{Ablations.}%
\label{sec:ablation}
\Cref{tab:ablation} examines the pretrained 3D prior and \aniact; \cref{sup:ablreadout,sup:shapeopt,sup:free} provide further ablations of the pose read-out, shape optimisation and input asset.

\emph{Pretrained prior.} 
We compare stage~2 initialised from pretrained weights and from scratch after 1{,}250 training steps, using the same data, training schedule and stage~1 samples. 
Without pretraining, errors are $39$--$71\%$ higher, particularly in per-frame geometry, where parts are incorrectly positioned relative to one another (see~\cref{fig:supablqual}a in supp. mat.). The pretrained prior thus supplies knowledge of object geometry and articulation, so that the model learns motion rather than object structure from scarce animated data. 

\emph{Agentic training data.}
Adding \aniact improves all metrics by $2$--$5\%$, with larger gains on clips involving substantial motion: CD-4D and CD-M improve by around $9\%$ on the middle third and $3$--$5\%$ on the most-moving third, while near-static clips degrade slightly ($1$--$2\%$).
This suggests that \aniact's diverse actions and extreme poses help recover articulations underrepresented in collected animations.
The gains are smaller on the most-moving clips, possibly because global translation errors contribute more to their reconstruction error and are less affected by additional articulation examples.
\section{Conclusion}%
\label{sec:conclusion}
Accurate video-driven 4D reconstruction need not sacrifice skeletal structure.
By transferring geometric and articulation priors from a pretrained rigged image-to-3D model, \method recovers motion on diverse, unseen skeletons while better preserving part rigidity through skeletal constraints.
Our results show that skeletal animation can match or surpass vertex-based deformation, producing structurally consistent, editable animations.
Future work includes extending our skeletal representation to capture non-rigid deformations, such as cloth motion and muscle bulges. 
Together with our agent-generated \aniact dataset and \bench benchmark, we hope this work advances general-purpose skeletal animation from video.
\label{lastcontentpage}
\section*{LLM Usage Statement}

Large language models are part of our method: a vision-language model (Gemini~3.8 Flash~\cite{gemini38flash}) reviews candidate clips during curation, and plans, generates and judges new motions (\cref{sec:data}).
Beyond the method, we used an LLM-based assistant (Claude) for auxiliary tasks, including figure preparation and paper editing.
The authors checked all results, claims and text, and take full responsibility for the content of the paper.

\iftoggle{cvprfinal}{
\section*{Acknowledgements}
This work is supported by the EPSRC Centre for Doctoral Training no.~EP/Y035070/1 and Clarendon scholarship.
It is also supported by the Royal Society Faraday Discovery Fellowship FDF\textbackslash{}S2\textbackslash{}251003.
The authors acknowledge the use of resources provided by the Zenith supercomputer, operated by the University of Cambridge and delivered in partnership with Dell Technologies and AMD. Zenith is funded by UK Research and Innovation (UKRI) under the UK AI Research Resource (AIRR; grant ST/Z000890/1), an initiative of the UK Government's Department for Business, Innovation, Science, and Trade (BIST), and the National Compute Resource (NCR; grant UKRI4064) programmes.
We thank Prof.~David Parker for his help in jointly applying for AIRR resources.
We also thank Prof.~Andrew Zisserman and Yufan Deng for insightful discussions.
}{}

{
    \small
    \bibliographystyle{cvpr27/ieeenat_fullname}
    \bibliography{bib/shortstrings,bib/main}
}

\clearpage
\iftoggle{cvprfinal}{}{\setcounter{page}{1}}%
\makeatletter
\def\cvprsect#1{\cvprsection[{#1}]{\texorpdfstring{\hskip -1em.~}{}#1}}
\def\cvprsubsect#1{\cvprsubsection[{#1}]{\texorpdfstring{\hskip -1em.~}{}#1}}
\def\suppnumberline#1{\hb@xt@\@tempdima{#1.\hfil}}
\makeatother
\twocolumn[{%
\renewcommand\twocolumn[1][]{#1}%
{\maketitlesupplementary\par}%
\noindent In this supplementary material, we provide additional details and results that complement the main paper. \iftoggle{cvprfinal}{The project page, \url{https://7angel4.github.io/ani-4d/}, shows}{The accompanying teaser video (\nolinkurl{teaser.mp4}) and offline project page (\nolinkurl{project_page/index.html}) show} more results of \method as videos. The code, model checkpoints, \aniact dataset and \bench benchmark with its evaluation code will be made publicly available for research purposes.\par
\let\numberline\suppnumberline
\edef\supptocdepth{\the\value{tocdepth}}%
\setcounter{tocdepth}{-1}%
\tableofcontents
\setcounter{tocdepth}{\supptocdepth}%
}]
\clearpage
\appendix
\addtocontents{toc}{\protect\setcounter{tocdepth}{2}}%

\section{Implementation details}%
\label{sup:impl}

\subsection{Posing by linear blend skinning}%
\label{sup:lbs}

Composing the rotations of the pose $\theta_t$ (\cref{sec:problem}) down the kinematic tree gives the world transformation $G_{t,j}$ of each joint, which poses the mesh by linear blend skinning (LBS)~\cite{lbs}:
\begin{equation}
\begin{split}
  G_{t,j} &= G_{t,\pi(j)} \begin{bmatrix} R_{t,j} & \mathbf{p}_j-\mathbf{p}_{\pi(j)} \\ \mathbf{0}^\top & 1 \end{bmatrix}, \\
  \mathbf{v}_{t,i} &= \textstyle\sum_{j=1}^{J} W_{ij}\, G_{t,j}\, G_{0,j}^{-1}\, \mathbf{v}_i ,
\end{split}
  \label{eq:lbs}
\end{equation}
in homogeneous coordinates, where the root's parent transformation $G_{t,\pi(1)}$ is the translation by $\Delta_t$ and $\mathbf{p}_{\pi(1)}=\mathbf{0}$.
The same transformations move each joint to $\mathbf{p}_{t,j}=G_{t,j}\,G_{0,j}^{-1}\,\mathbf{p}_j$, so the outputs of frame $t$ in \cref{eq:problem} are the mesh $\mathcal{M}_t$, \ie $M$ with its vertices moved to $\mathbf{v}_{t,i}$, and the skeleton $\mathcal{S}_t$, \ie $S$ with its joints moved to $\mathbf{p}_{t,j}$.

\subsection{Architecture and pretrained components}%
\label{sup:arch}

Our architecture builds on AniGen~\cite{anigen}, which represents each asset in a normalised cube centred on the object, with unit longest side. We use its following pretrained components:
\begin{itemize}[leftmargin=*,itemsep=2pt,topsep=2pt]
    \item \textbf{Sparse-structure (SS):} \texttt{ss\_flow\_duet} (1.16B parameters; coupled 24-block shape and skeleton streams generating $16^3$ latent grids with 8 and 4 channels, respectively) and its autoencoder \texttt{ss\_dae}, which decodes surface and skeleton occupancy (each bone is a line thickened by two voxels).
    \item \textbf{Structured-latent (SLAT):} \texttt{slat\_flow\_auto} (0.91B parameters; coupled 24-block shape, skinning and skeleton streams generating 8, 8 and 4 channels per voxel, respectively) and its autoencoder \texttt{slat\_dae}.
    \item \textbf{Image encoder:} DINOv2 ViT-L/14~\cite{dinov2} with registers~\cite{registers}, at $518$ pixels.
\end{itemize}
The frozen SLAT decoders map shape and skinning latents to a mesh and skinning weights, and skeleton latents to votes for joint and parent positions, grouped to recover the kinematic tree.
All autoencoders and the image encoder remain frozen; gradients pass through the SS decoder for stage~1's occupancy loss (\cref{sup:training}). 

Temporal attention follows the window-and-anchor mask of \cref{sec:stage1}, implemented as variable-length attention over admitted key segments, with cost linear in window length. Rotary frame-index encoding uses a quarter of each head's channel pairs.

\begin{figure}[t]
\centering
\includegraphics[width=\columnwidth]{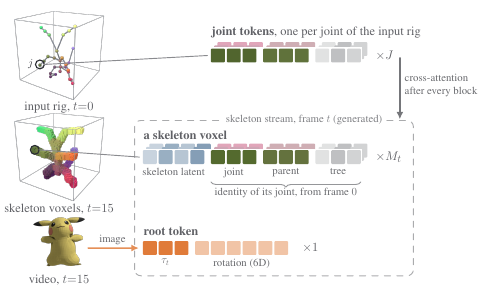}
\caption{\textbf{Stage~2 skeleton stream} at frame $t=15$ of \cref{fig:pipeline}.
Each of the $M_t$ skeleton voxels carries a skeleton latent and a 9-number joint identity (visualised in RGB), encoding its joint's and parent's initial positions and its position in the kinematic tree. After each block, the stream cross-attends to $J$ tokens, one per input joint, encoded with the same identities. A root token per frame encodes the root's translation $\tau_t$ (\cref{eq:roottoken}) and rotation relative to frame~0, and attends to the corresponding video frame.}%
\label{fig:tokens}
\end{figure}

\paragraph{New layers.}
Stage~2 widens the skeleton latent from 4 to 13 channels to accommodate joint identities, using zero-initialised input columns and output rows to preserve pretrained behaviour at initialisation.
During training, each skeleton voxel receives the identity of its nearest posed joint, with at least one voxel assigned per joint.
After every block, the skeleton stream cross-attends to one token per input joint through a zero-initialised layer.
The root token has its own input and output layers, sits in the skeleton stream's trunk, and cross-attends to its frame's image after every block (\cref{fig:tokens}).

\subsection{Training}%
\label{sup:training}

Both stages are initialised from AniGen's pretrained weights~\cite{anigen} and trained with the flow-matching loss of \cref{sec:anigen}, with the settings below.
\begin{itemize}[leftmargin=*,itemsep=2pt,topsep=2pt]
    \item \textbf{Data.} Both stages use the full training split across all 16 cameras. Each clip contributes its first 16 frames, encoded independently by the frozen pretrained encoders. For non-front views, the meshes are rotated about the framing centre to bring that camera into the front-camera frame, in which the model generates. Windows exceeding 260{,}000 surface voxels are skipped.
    \item \textbf{Stage~1.} We train only the self-attention layers (201.6M of 1.16B parameters), starting from \texttt{ss\_flow\_duet}. 
    An occupancy loss with weight $1$ also compares the decoded clean estimate $\hat x_0=x_s-s\,v_\phi$ with the ground-truth occupancy on four frames per window.
    \item \textbf{Stage~2.} We train the layers specified in \cref{sec:stage2} (339.7M of 0.98B parameters), starting from \texttt{slat\_flow\_auto}. 
    With probability $0.7$ per later frame, we remove up to $30\%$ of its skeleton voxels and add up to $30\%$ from their surrounding shell, then re-encode the targets with the frozen encoder. The root token uses $\sigma=(0.0214,\,0.0766,\,0.0279)$ in \cref{eq:roottoken}, the root's RMS translation along each axis over 110 training windows, in units of the first-frame cube.
    \item \textbf{Optimisation.} We use AdamW with batch size 128, gradient-norm clipping at 1, a 0.999 exponential moving average of weights (used for sampling), and bf16 mixed precision with fp32 weights. For classifier-free guidance (CFG)~\cite{cfg}, $10\%$ of training windows omit video conditioning. Learning rates are $10^{-4}$ for stage~1's self-attention and stage~2's skeleton stream and new layers, and $2\times10^{-5}$ for stage~2's shape and skinning self-attention. They warm up over 300 steps, then decay by cosine to $10\%$ of their peaks.
    \item \textbf{Hardware.} Stage~1 uses 32 AMD MI355X GPUs and stage~2 uses 16, with gradient accumulation to batch 128; training compute is reported in \cref{sup:cost}.
\end{itemize}

\subsection{Inference}

Each stage uses 25 Euler steps, with inference taking about 10\,s per frame on one GPU (\cref{sup:cost}).
Stage~1 draws two samples with video-conditioned CFG at scale $3$, averaging their decoded occupancy logits before thresholding at zero.
Stage~2 samples without guidance, and the root translation is the average of the root tokens of four short, five-step samples.
Generated surfaces exceeding 260{,}000 voxels are thinned to that limit, so that stage~2 receives no window larger than those it was trained on.
No test-time optimisation is performed except optional shape optimisation (\cref{sup:shapeopt}).

\subsection{Video-only 4D reconstruction}%
\label{sup:videoonly}

Without a given asset (\cref{sec:free}), we use off-the-shelf models with their released settings to generate one from the first frame.
TRELLIS.2~\cite{trellis2} (4B model, $512$-pixel pipeline) generates six meshes from the masked frame, each remeshed into a watertight surface of about 20{,}000 faces with colours from its texture voxels.
If all six are flat cards reproducing the image, we draw six more with the subject on mid-grey rather than black.
SkinTokens~\cite{skintokens} (recommended checkpoint and demonstration settings) then predicts each mesh's joints, hierarchy and skinning weights.

Since the generated assets have canonical orientations, we align each candidate to the first frame by fitting a camera.
We estimate the viewing direction by comparing multi-view renders with the frame, then refine rotation and translation by silhouette overlap.
The candidate with the best overlap is rotated so that the model's canonical camera matches the video's first-frame view, then normalised as any input asset.
No ground-truth mesh, rig or camera is used.
Replacing TRELLIS.2 and SkinTokens with AniGen~\cite{anigen} in this procedure gives the AniGen results in \cref{tab:firstframe}.

\paragraph{Evaluation.}
\label{sup:genmetrics}
Generated outputs differ in topology and coordinate frame from the ground truth. We therefore fit a similarity transform between the generated first-frame asset and the ground truth by two-way closest-point alignment, applying it throughout the sequence. All methods using this asset share the same transform, ensuring consistent alignment without independently optimising each method's output.

\subsection{Computational cost}%
\label{sup:cost}

\Cref{tab:supcost} reports inference time on one AMD MI355X GPU, averaged over \bench's 50 front-camera windows, excluding model loading.
Peak GPU memory allocation is $12.0$\,GiB for stage~1 and $14.3$\,GiB for stage~2; encoding the input asset takes about $2$\,s.
The networks total 3.15B parameters, of which 541.3M are trained.

\begin{table}[h]
\caption{\textbf{Inference time} per 16-frame window on one AMD MI355X GPU, averaged over \bench's 50 front-camera windows, excluding model loading. Optional shape optimisation (\cref{sup:shapeopt}) is excluded from the total.}%
\label{tab:supcost}
\centering\small
\setlength{\tabcolsep}{3.5pt}
\begin{tabular}{lrr}
\toprule
step & seconds & share \\
\midrule
stage~1 sampling and decoding & 78.0 & 46.8\% \\
stage~2 sampling & 65.5 & 39.3\% \\
root translation & 15.1 & 9.1\% \\
pose read-out & 7.5 & 4.5\% \\
image encoding, skeleton decoding, skinning & 0.5 & 0.3\% \\
\midrule
total per 16-frame window & 166.7 & 100\% \\
\midrule
optional shape optimisation & 10.5 & +6.3\% \\
\bottomrule
\end{tabular}
\end{table}

Training took approximately 2{,}100 GPU-hours for stage~1 and 1{,}900 for stage~2, plus 600 for encoding training windows with the frozen encoders.

\section{Pose read-out details}%
\label{sup:readout}

The read-out requires no gradient-based optimisation: apart from the frozen skeleton decoder, it uses closed-form updates with fixed numbers of passes.

\begin{figure}[t]
\centering
\includegraphics[width=\columnwidth]{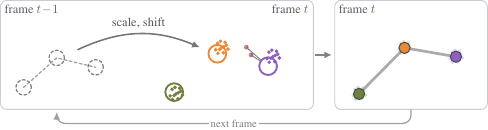}
\caption{\textbf{Joint tracking} in step~2 of the read-out (\cref{fig:readout}).
The previous frame's joints (dashed rings) are carried into the current frame's cube (solid rings) by a scale and shift estimated from its votes (dots, coloured by tag).
Votes are assigned by tag and position, so an ambiguous tag (two-tone) is resolved by proximity to the tracked joint (left).
Each joint is then the confidence-weighted mean of its votes (right).}%
\label{fig:tracking}
\end{figure}

\paragraph{Assignment (step~2).}
Tracking starts from the input skeleton at frame~0.
Subsequent frames use the joints recovered in step~3, with joints on implausibly long or short bones pulled towards their positions on the posed input rig.
To align the tracked skeleton with the current frame's cube (\cref{fig:tracking}), we match votes to their nearest tracked joints, discard pairs further than three times the median distance, and estimate a scale and shift (without rotation) by least squares.
This is repeated six times, constraining the scale to within a factor of two.
Each vote $v$, at position $x_v$ and with tag $e_v$, is then assigned to
\begin{equation}
  j(v) = \operatorname*{arg\,min}_{j} \; \frac{\lVert x_v - \tilde{p}_{t,j}\rVert^2}{s_p} + \lambda\,\frac{\lVert e_v - e_j\rVert^2}{s_e},
  \label{eq:assign}
\end{equation}
where $\tilde{p}_{t,j}$ is the tracked position of joint $j$ mapped into frame $t$'s cube, $e_j$ its identity, $s_p$ and $s_e$ the median nearest-joint squared distances in position and identity over the frame's votes, and $\lambda=16$, selected on validation windows.
The scales and the rejection threshold above use medians rather than means, so that stray votes, far from every joint in position or tag, do not inflate them.

\paragraph{Regulariser (step~4).}
Two components of \cref{eq:fit} guard against errors in decoded joint positions: bone-plausibility weighting and temporal smoothing, jointly ablated in \cref{tab:supablation}.
The weight $\omega_{t,c}=\exp\!\big(-\log^2\!\ell_{t,c}/(2\kappa^2)\big)$, where $\ell_{t,c}$ is the decoded-to-initial bone-length ratio, discounts bones distorted by inaccurate votes.
The temporal term pulls rotations towards those of neighbouring frames, reducing frame-to-frame jitter.
Without these components, all bone weights equal one and $\beta=0$; the initial-pose prior remains.
We use $\kappa=0.35$, $\eta=0.02$ and $\beta=0.05$.

\paragraph{Pose (step~4) in closed form.}
Joint trajectories are first smoothed with a temporal Gaussian of one-frame width, keeping frame~0 fixed.
Expanding \cref{eq:fit} and using rotation-invariant lengths reduces the objective to a constant minus $2\operatorname{tr}(R^\top M_{t,j})$, where
\begin{equation}
  M_{t,j} = \textstyle\sum_c \omega_{t,c}\, b_{t,c}\, r_c^{\top} + \eta^2 \mathbf{I} + \beta^2 \sum_{t'=t\pm1} R_{t',j}.
  \label{eq:fitmatrix}
\end{equation}
The minimiser is the polar factor of $M_{t,j}$ (the orthogonal Procrustes solution). Given its singular value decomposition $M_{t,j}=U\Sigma V^\top$,
\begin{equation}
  R_{t,j} = U \operatorname{diag}\!\big(1,\,1,\,\det(UV^\top)\big)\,V^\top.
  \label{eq:polar}
\end{equation}
Joints are processed top-down so that observed child-bone vectors $b_{t,c}$ are expressed in their parent's frame.
Because temporal regularisation couples neighbouring frames' joint rotations, we apply the closed form to each frame in turn for three passes, using the current neighbouring estimates. 

\section{Dataset and benchmark}%
\label{sup:data}

\subsection{Composition}

Of the 15,100 clips, 14,917 are used for training, with 133 reserved for validation and 50 held out for testing in \bench.

\begin{table}[h]
\caption{\textbf{Dataset composition} by source and split (number of clips). All 15,100 clips are rigged and rendered from 16 viewpoints, averaging 41 joints per rig. The 50 test clips form \bench.}%
\label{tab:corpus}
\centering\small
\setlength{\tabcolsep}{3.4pt}
\begin{tabular}{lrrrrr}
\toprule
& \multicolumn{4}{c}{collected} & \aniact \\
\cmidrule(lr){2-5}
& train & val & test & total & train \\
\midrule
Truebones Zoo~\cite{truebones} & 57 & 10 & 8 & 75 & 45 \\
Objaverse~\cite{objaverse} & 2,842 & 55 & 29 & 2,926 & 2,574 \\
Objaverse-XL~\cite{objaversexl} & 7,618 & 68 & 13 & 7,699 & 1,781 \\
\midrule
\textbf{total} & \textbf{10,517} & \textbf{133} & \textbf{50} & \textbf{10,700} & \textbf{4,400} \\
\bottomrule
\end{tabular}
\end{table}

\subsection{Conversion}

Each source file is imported into Blender and its animation baked, with one clip per animation.
The first frame defines the initial mesh and skeleton, including joint positions, hierarchy and skinning weights.
Local joint rotations and root translations are re-extracted relative to this initial pose, so that LBS reproduces the original animation.
Zero-length bones with coincident motion are merged, skinless joint chains above the root are folded into it, and each clip is normalised by its first-frame bounding box.

Clips are rendered with their materials, losslessly and with alpha, from 16 cameras framed on the sequence's union bounding box.
The front camera has azimuth $-90^\circ$ and elevation $0^\circ$; the other cameras $k=1,\ldots,15$ have azimuth $-90^\circ+22.5^\circ k$ and elevation $20^\circ$, $35^\circ$, $5^\circ$ or $50^\circ$ for $k\bmod4=0,1,2,3$, respectively.
Each input frame is cropped around the subject over the window, placed on black and resized to $518$ pixels, matching the pretrained model's input format.

\subsection{Curation}%
\label{sup:curation}

\begin{table}[h]
\caption{\textbf{Curation of 85{,}872 candidate clips.} Rejection counts by rule-based audits, vision-language and human review.}%
\label{tab:supcuration}
\centering\small
\setlength{\tabcolsep}{2.5pt}
\begin{tabular}{lr}
\toprule
reason & clips \\
\midrule
missing, colourless or unshaded texture & 41{,}108 \\
fewer than 16 frames & 8{,}998 \\
failed rig, motion or render checks & 17{,}904 \\
multiple mesh objects & 5{,}428 \\
degenerate rig/mesh (\eg, one joint, $>$300{,}000 vertices) & 143 \\
duplicate clips & 5 \\
skeleton shared with \bench & 221 \\
\midrule
vision-language review & 1{,}111 \\
human review & 254 \\
\midrule
kept & 10{,}700 \\
\bottomrule
\end{tabular}
\end{table}

Rule-based audits precede vision-language review~\cite{gemini38flash} and human inspection of flagged or borderline clips.
Repairable defects, such as misassigned textures or incorrect up axes, are fixed per asset rather than rejected.

\subsection{The motion-generation agent}%
\label{sup:agent}

\paragraph{Model and inputs.}
The agent uses Gemini~3.8 Flash~\cite{gemini38flash} for planning, animation and judging. 
It receives a textured render of the asset in its initial pose, a numbered skeleton diagram in three orthographic views, and a joint table (index, name, parent, initial position, bone vector, subtree size and mirror pair).
The diagram links visible parts to joint indices, which is useful when joint names are generic; the model also reports its inferred body plan.

\paragraph{Animation.}
Each action spans 48--120 frames with 4--24 keyframes, specifying joint rotations in degrees about world-aligned axes.
Keyframes may be held or interpolated by quaternion splines, starting from the initial pose.
In our converted rigs, joint frames are aligned with the world axes in the initial pose, allowing the model to specify rotations in a common frame.

\begin{figure*}[t]
\centering
\includegraphics[width=\textwidth]{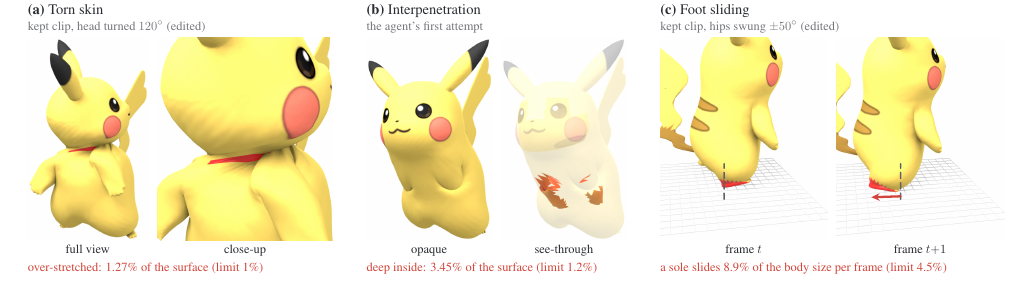}
\caption{\textbf{The critic's three checks} on a generated clip, with measured errors and rejection thresholds below each example.
(a)~\textbf{Torn skin:} rotating the head by $120^\circ$ stretches highlighted faces beyond three times their initial edge lengths.
(b)~\textbf{Interpenetration:} the agent's initial animation places the hands inside the body (red).
(c)~\textbf{Foot sliding:} swinging the hips causes the feet to shuffle; the dashed line marks the initial sole position and the arrow its displacement between consecutive frames.}%
\label{fig:critic}
\end{figure*}

\paragraph{Geometric checks.}
The critic rejects clips that violate any of three criteria (\cref{fig:critic}):
\begin{itemize}[leftmargin=*,itemsep=1pt,topsep=2pt]
    \item \textbf{Torn skin:} an edge stretches beyond $15\%$ of body size, or over $1\%$ of the surface has edges exceeding three times their initial length.
    \item \textbf{Interpenetration:} over $1.2\%$ of the surface penetrates a part at least three bones away by more than $1\%$ of body size, excluding penetration present initially.
    \item \textbf{Foot sliding:} ground-contact points of a body part move together by more than $4.5\%$ of body size per frame, averaged over three frames. Rotation in place is allowed, and swimming, flying and slithering bodies are exempt. Failing clips are corrected by shifting the object to keep its contact points in place, then rechecked.
\end{itemize}

\paragraph{Judge and revision.}
A separate VLM call receives the initial-pose render and a contact sheet of ten frames from front and side views.
It identifies the action among 12 shuffled labels: the intended action, three other planned actions and eight unanimated distractors.
The judge also rates physical plausibility, naturalness, anatomy and confidence on five-point scales, and reports artefacts.
A clip is accepted only if the action is correctly identified, all scores are at least 3, and all geometric checks pass.
Failed clips return to the actor with feedback for up to two revisions; clips failing only by penetration are first repaired by rotating the offending chain $8^\circ$--$32^\circ$ away from contact.

\subsection{\bench}%
\label{sup:bench}

\begin{figure}[t]
\centering
\includegraphics[width=\columnwidth]{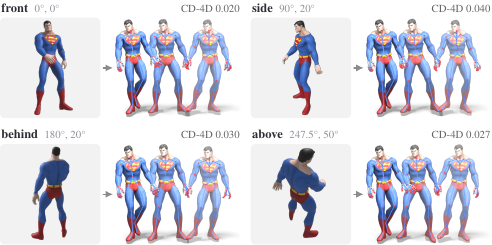}
\caption{\textbf{One \bench clip from four viewpoints}. 
For each viewpoint, the input at frame~7 (left) and reconstructions at frames 0, 7 and 15 (right) are shown in the clip's coordinate frame from a common camera (later frames faded).
CD-4D is reported for each reconstruction; camera labels give azimuth relative to the front view and elevation.}%
\label{fig:anibench}
\end{figure}

\bench comprises 50 clips (\cref{tab:corpus}) with skeletons held out from training.
The Truebones Zoo clips come from two held-out species (goat and seagull), while Objaverse and Objaverse-XL test rigs differ from training rigs in joint names, hierarchy or bone lengths. 
Each clip is evaluated over 16 frames from four cameras (\cref{fig:anibench}): front ($0^\circ$, $0^\circ$), side ($90^\circ$, $20^\circ$), behind ($180^\circ$, $20^\circ$) and above ($247.5^\circ$, $50^\circ$), with angles denoting azimuth relative to the front camera and elevation.
This yields 200 input videos.
For each viewpoint, methods receive the corresponding video and first-frame asset rotated into that camera's frame.

\section{Metrics}%
\label{sup:metrics}

All metrics compare predictions with ground truth in the clip's coordinate frame; generated first-frame outputs are aligned as described in \cref{sup:genmetrics}.

\subsection{Chamfer metrics}

We use ActionBench's evaluation code~\cite{actionmesh}. Both sequences are normalised to $[-1,1]^3$ using the window's union bounding box, and surface points are sampled in each frame. The symmetric Chamfer distance is
\begin{equation}
\begin{split}
  \mathrm{CD}(S,\hat S) &= d(S,\hat S) + d(\hat S,S), \\
  d(A,B) &= \tfrac{1}{|A|}\textstyle\sum_{a\in A}\min_{b\in B}\lVert a-b\rVert,
\end{split}
\label{eq:cd}
\end{equation}
using unsquared distances.
Predictions are aligned to ground truth by iterative closest point registration, with three variants: 
\textbf{CD-3D} aligns each frame independently, measuring per-frame shape;
\textbf{CD-4D} aligns only the first frame and applies that transform throughout, also measuring global motion;
\textbf{CD-M} fixes nearest-neighbour correspondences between the aligned first frames and tracks those points through the sequence, measuring motion.

\subsection{Joint error}

MPJPE follows SkelMo~\cite{skelmo}: we fit the ground-truth initial skeleton to each output mesh by optimising per-joint rotations and root translation through LBS with the true skinning weights.
For ground-truth first-frame assets, vertex correspondence is known; SkelMo's predicted joints are used directly.
For generated assets, true vertices are matched to their nearest output vertices (\cref{sup:genmetrics}); Sculpt4D lacks temporal correspondence, so MPJPE is undefined.
Fitted joints are compared with ground truth after first-frame similarity alignment, normalised by initial skeleton size and averaged over frames.
Fitting the ground-truth meshes themselves yields an MPJPE of $0.0019$.

\subsection{Appearance}

We compute PSNR, SSIM~\cite{ssim}, LPIPS~\cite{lpips}, CLIP similarity~\cite{clip} and FVD~\cite{fvd} using Mesh4D's evaluation code~\cite{mesh4d}, which computes FVD between each predicted and ground-truth video rather than between video sets.
We render all outputs and ground truth identically ourselves, from four cameras as in Mesh4D: the front view and azimuth offsets of $90^\circ$, $180^\circ$ and $270^\circ$.
Scores are averaged over views, each using a fixed crop around the ground truth across the window.
Outputs use the input asset's colours; for generated assets, colours are transferred from nearest ground-truth vertices (\cref{sup:genmetrics}), so appearance is evaluated under a common texture.
Frame~0 is excluded.

\section{Baselines}%
\label{sup:baselines}

\begin{itemize}[leftmargin=*,itemsep=2pt,topsep=2pt]
    \item \textbf{ActionMesh~\cite{actionmesh}.} Official mesh-conditioned model, given the input mesh and subject-cropped video, preserving input vertex correspondence.
    \item \textbf{Motion 3-to-4~\cite{motion324}.} Official release with the same inputs as ActionMesh, preserving vertex correspondence.
    \item \textbf{Mesh4D~\cite{mesh4d}.} Official 16-frame model with the same inputs.
    \item \textbf{SkelMo~\cite{skelmo}.} Authors' updated release, applied to our rigged assets.
    \item \textbf{MoCapAnything V2~\cite{mocapanything2}.} Official end-to-end model using its custom-rig path, given the same video crops and rigged asset, with frame~0 as its reference and rest pose. Each joint's predicted transformation is made relative to its first-frame prediction, ensuring the output starts from the input pose, and applied to the input mesh by LBS. As it predicts no global translation, the root stays at its initial position. Results are reported in \cref{sup:mocap}.
    \item \textbf{Sculpt4D~\cite{sculpt4d}.} Official 16-frame model with the same video crops, replacing its NVIDIA-specific attention kernel with equivalent PyTorch masked attention for AMD GPUs. It generates independent meshes without an input asset, so we evaluate it only in the video-only setting; CD-M, MPJPE and appearance metrics are undefined due to missing temporal correspondence.
\end{itemize}

\paragraph{Video-only setting.}
All baselines except Sculpt4D receive the generated first-frame asset (\cref{sup:videoonly}) instead of ground truth: the mesh for vertex-based methods and the mesh and rig for SkelMo and MoCapAnything V2.

\paragraph{Other methods.} 
We do not compare with Helix4D~\cite{helix4d} and BLARM~\cite{blarm}, whose code is not released, nor with UniMate~\cite{unimate}, which generates motion from text rather than video.

\section{Additional results}%
\label{sup:results}
\label{sup:motion}

\subsection{Comparison with skeleton-based methods}%
\label{sup:mocap}

\begin{table*}[t]
\caption{\textbf{Comparison with skeleton-based methods} on (a) \bench with ground-truth assets, (b) \bench with generated assets, and (c) MeshBench over 6 frames, following \cref{tab:main,tab:meshbench}. SkelMo and \method (feed-forward) are repeated for reference.}%
\label{tab:supmocap}
\centering\footnotesize
\setlength{\tabcolsep}{4pt}
\begin{tabular}{l cccc ccccc}
\toprule
& \multicolumn{4}{c}{geometry, motion and joints} & \multicolumn{5}{c}{appearance from four views} \\
\cmidrule(lr){2-5}\cmidrule(lr){6-10}
& CD-3D$\downarrow$ & CD-4D$\downarrow$ & CD-M$\downarrow$ & MPJPE$\downarrow$ & PSNR$\uparrow$ & SSIM$\uparrow$ & LPIPS$\downarrow$ & CLIP$\uparrow$ & FVD$\downarrow$ \\
\midrule
\multicolumn{10}{l}{\emph{(a) \bench, ground-truth first-frame mesh and rig}} \\
SkelMo~\cite{skelmo} & 0.0324  &  0.0616  &  0.1380  &  0.0565  &  18.34  &  0.8958  &  0.0900  &  0.9747  &  491.4 \\
MoCapAnything V2~\cite{mocapanything2} & 0.0383 & 0.1023 & 0.2191 & 0.0869 & 16.81 & 0.8788 & 0.1179 & 0.9653 & 664.0 \\
\method (feed-forward) & 0.0226 & 0.0408 & 0.0928 & 0.0364 & 19.48 & 0.9060 & 0.0758 & 0.9801 & 365.1 \\
\midrule
\multicolumn{10}{l}{\emph{(b) \bench, first-frame mesh from TRELLIS.2~\cite{trellis2} and rig from SkinTokens~\cite{skintokens}}} \\
SkelMo~\cite{skelmo} & 0.0621  &  0.1056  &  0.2026  &  0.0794  &  14.91  &  0.8575  &  0.1596  &  0.9340  &  901.8 \\
MoCapAnything V2~\cite{mocapanything2} & 0.0697 & 0.1361 & 0.2903 & 0.1112 & 14.05 & 0.8475 & 0.1754 & 0.9273 & 1092.3 \\
\method (feed-forward) & 0.0532 & 0.0764 & 0.1422 & 0.0513 & 15.55 & 0.8653 & 0.1469 & 0.9381 & 819.9 \\
\midrule
\multicolumn{10}{l}{\emph{(c) MeshBench~\cite{mesh4d}, video only, 6 frames}} \\
SkelMo~\cite{skelmo} & 0.0659  &  0.1216  &  0.2188  &  0.0631 & --- & --- & --- & --- & --- \\
MoCapAnything V2~\cite{mocapanything2} & 0.0695 & 0.1445 & 0.2691 & 0.0851 & --- & --- & --- & --- & --- \\
\method (feed-forward) & 0.0603 & 0.1122 & 0.1963 & 0.0528 & --- & --- & --- & --- & --- \\
\bottomrule
\end{tabular}
\end{table*}

Unlike vertex-based methods, SkelMo~\cite{skelmo}, MoCapAnything V2~\cite{mocapanything2} and \method animate a given rig through joint transformations. \Cref{tab:supmocap} shows that \method outperforms both baselines across all reported metrics and settings. MoCapAnything V2 predicts no global translation, contributing to its larger motion errors (\cref{tab:suptransl}).


\begin{table*}[t]
\caption{\textbf{CD-4D on \bench} by motion magnitude and input viewpoint, with ground-truth first-frame assets as in \cref{tab:main}a. Sculpt4D~\cite{sculpt4d} is excluded as it does not accept a ground-truth first-frame asset as input. Clips are grouped into thirds by the MPJPE of holding the input still (17, 16 and 17 clips; medians $0.009$, $0.035$ and $0.122$). Motion-group results average four viewpoints; viewpoint results average all 50 clips (\cref{sup:bench}). Bold and underline mark the best and second-best results per column, respectively.}%
\label{tab:supmotion}
\centering\footnotesize
\setlength{\tabcolsep}{6pt}
\begin{tabular}{l ccc cccc}
\toprule
& \multicolumn{3}{c}{by motion} & \multicolumn{4}{c}{by input viewpoint} \\
\cmidrule(lr){2-4}\cmidrule(lr){5-8}
& least & middle & most & front & side & behind & above \\
\midrule
ActionMesh~\cite{actionmesh}   & 0.0182 & 0.0402 & 0.1265 & 0.0542 & 0.0578 & 0.0631 & 0.0730 \\
Motion 3-to-4~\cite{motion324} & 0.0184 & 0.0410 & 0.1388 & 0.0628 & 0.0651 & 0.0600 & 0.0784 \\
Mesh4D~\cite{mesh4d}           & 0.0294 & 0.0497 & \underline{0.0985} & \underline{0.0515} & 0.0600 & \underline{0.0585} & 0.0677 \\
SkelMo~\cite{skelmo}           & \underline{0.0180} & \underline{0.0389} & 0.1265 & 0.0610 & \underline{0.0566} & 0.0653 & \underline{0.0636} \\
MoCapAnything V2~\cite{mocapanything2} & 0.0451 & 0.0690 & 0.1910 & 0.0935 & 0.0945 & 0.1002 & 0.1211 \\
\textbf{\method (feed-forward)} & \textbf{0.0170} & \textbf{0.0315} & \textbf{0.0733} & \textbf{0.0360} & \textbf{0.0391} & \textbf{0.0439} & \textbf{0.0442} \\
\bottomrule
\end{tabular}
\end{table*}

\subsection{Amount of motion}%
\label{sup:motionthirds}

\Cref{tab:supmotion} breaks down CD-4D by joint motion and input viewpoint (\cref{sup:viewpoint}).
\method achieves the lowest error in every group, with its advantage over the best baseline growing from $6\%$ on the least-moving clips to $19\%$ on the middle third and $26\%$ on the most-moving third.

On nearly static clips, \method stays closest to the input pose, while Mesh4D and MoCapAnything V2 show larger deviations.
SkelMo remains competitive on the least- and middle-moving clips, potentially because its joint-position prediction and inverse kinematics favour conservative poses that suffice for modest motions. 
%
For substantial motion, ActionMesh, Motion 3-to-4 and SkelMo have $1.7$--$1.9$ times our error, while Mesh4D performs relatively better, potentially benefiting from its sequence-level latent that models motion coherently across frames. Yet, its flexible vertex deformations can introduce unwanted changes on nearly static clips and distort rigid parts, such as when it stretches the knight's sword in \cref{fig:supqual} (row~6).

These results suggest that accurate reconstruction requires both faithful motion recovery and structural preservation: a skeletal representation alone is insufficient, while \method benefits from pretrained articulation priors and diverse motion training.

\subsection{Input viewpoint}%
\label{sup:viewpoint}

\method achieves the lowest CD-4D across all viewpoints (\cref{tab:supmotion}).
The above view is particularly challenging for all baselines except SkelMo, with errors $13$--$21\%$ higher than their second-worst view.
In contrast, \method performs nearly as well from above as from behind ($0.0442$ \vs $0.0439$), possibly benefiting from training on 16 camera views.

\subsection{Global translation}%
\label{sup:transl}

\begin{table}[h]
\caption{\textbf{Global translation error} on \bench with ground-truth first-frame assets and baselines as in \cref{tab:supmotion}: 3D centroid distance after first-frame alignment, normalised by object size (\%; lower is better). Results are averaged over all frames, at the last frame, and over clips grouped into thirds by ground-truth centroid travel (17, 16 and 17 clips; median travel $0.2\%$, $1.3\%$ and $7.3\%$). Bold and underline mark the best and second-best per column.}%
\label{tab:suptransl}
\centering\small
\setlength{\tabcolsep}{2.6pt}
\begin{tabular}{lccccc}
\toprule
& & & \multicolumn{3}{c}{clips, by travel} \\
\cmidrule(lr){4-6}
& all & last frame & least & middle & most \\
\midrule
ActionMesh~\cite{actionmesh}   & 3.09 & 5.46 & \underline{0.54} & 1.45 & 7.19 \\
Motion 3-to-4~\cite{motion324} & 3.20 & 5.64 & 0.67 & \underline{1.26} & 7.56 \\
Mesh4D~\cite{mesh4d}           & 2.94 & 5.21 & 1.38 & 2.04 & \underline{5.34} \\
SkelMo~\cite{skelmo}           & \underline{2.90} & \underline{5.02} & 0.58 & 1.34 & 6.70 \\
MoCapAnything V2~\cite{mocapanything2} & 4.60 & 8.11 & 1.19 & 2.12 & 10.36 \\
\midrule
\textbf{\method (feed-forward)} & \textbf{2.02} & \textbf{3.35} & \textbf{0.50} & \textbf{1.01} & \textbf{4.48} \\
\bottomrule
\end{tabular}
\end{table}

\begin{figure*}[t]
\centering
\includegraphics[width=\textwidth]{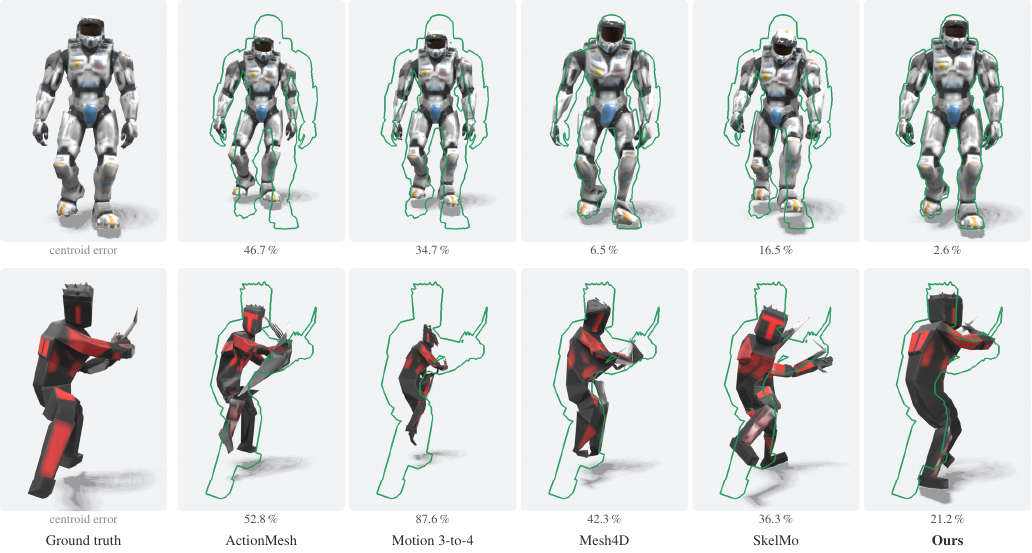}
\caption{\textbf{Global translation} on the two \bench clips with the greatest travel towards the input camera ($46\%$ and $74\%$ of object size), shown at the last frame. Green outlines show ground truth; numbers give centroid errors as percentages of object size.}%
\label{fig:transl}
\end{figure*}

Unlike vertex-based methods that recover global motion through vertex deformations, \method predicts translation explicitly through its root token.
\Cref{tab:suptransl} shows that \method achieves the lowest translation error ($2.02\%$ on average), with a larger advantage at the last frame.
SkelMo also uses skeletal animation but has higher errors, while MoCapAnything V2 predicts no global translation, indicating that skeletal representation alone does not ensure accurate global motion.
Our video-conditioned root token provides an explicit mechanism for recovering it.
Mesh4D comes closest on the most-travelling clips ($5.34\%$ \vs our $4.48\%$), showing that coherent vertex-based deformation can also capture large translations.
\Cref{fig:transl} illustrates large translations recovered by \method but missed by ActionMesh, Motion 3-to-4 and SkelMo.

\subsection{Qualitative error analysis}%
\label{sup:strain}

\begin{figure*}[p]
\centering
\includegraphics[width=\textwidth]{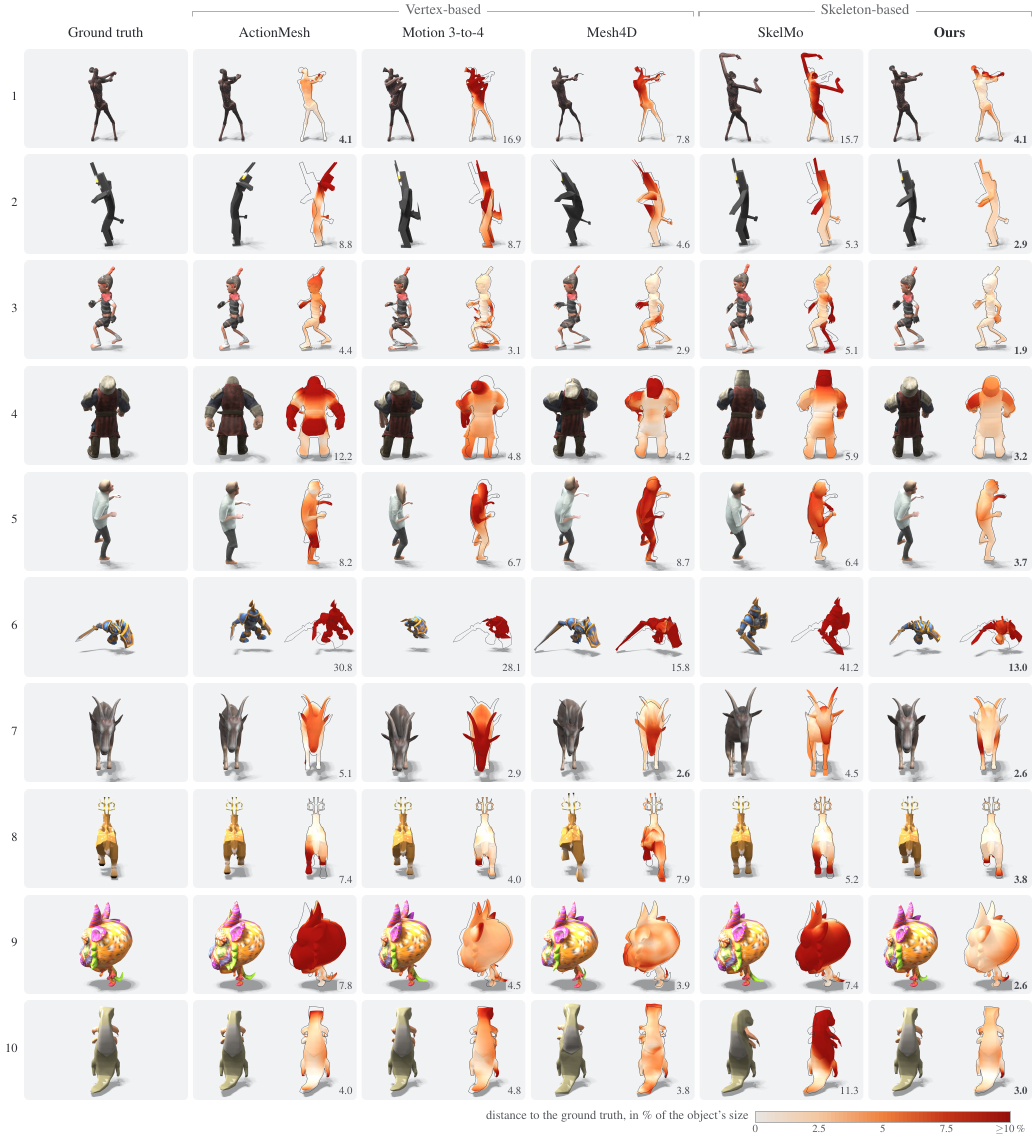}
\caption{\textbf{Additional qualitative comparisons on \bench.} Each row shows the frame in the second half of the window with the greatest ground-truth motion from frame~0. Ground truth (left) is shown from the input viewpoint; outputs are shown with input colours and per-vertex errors after first-frame alignment (\% of object size). Ground-truth silhouettes are outlined, and mean errors appear at the bottom right (best in bold).}%
\label{fig:supqual}
\end{figure*}

\Cref{fig:supqual} provides additional qualitative comparisons with per-vertex error maps. 
Vertex-based methods often distort geometry or underestimate motion: \eg Motion 3-to-4 tears the goblin's shorts (row~3) and deforms the knight's body (row~6), Mesh4D stretches the knight's sword, and ActionMesh underestimates the dwarf's (row~4) and knight's motion. 
On the other hand, SkelMo preserves skeletal structure but often misplaces parts (rows~4, 5, 7 and 10), consistent with its conservative motion predictions (\cref{tab:supmotion}).
In contrast, \method preserves rigid parts while recovering their poses more accurately.

\renewcommand{\dblfloatpagefraction}{0.8}

\section{Ablation studies}%
\label{sup:ablations}

\subsection{Pretrained prior and agentic training data}%
\label{sup:ablmain}

\begin{table*}[tp]
\caption{\textbf{Additional ablations} of the pretrained prior and \aniact (\cref{tab:ablation}), reporting CD-4D by input viewpoint and appearance metrics averaged over four views. Bold marks the best per group.}%
\label{tab:supablmain}
\centering\footnotesize
\setlength{\tabcolsep}{4pt}
\begin{tabular}{l cccc ccccc}
\toprule
& \multicolumn{4}{c}{CD-4D$\downarrow$ from each input viewpoint} & \multicolumn{5}{c}{appearance from four views} \\
\cmidrule(lr){2-5}\cmidrule(lr){6-10}
& front & side & behind & above & PSNR$\uparrow$ & SSIM$\uparrow$ & LPIPS$\downarrow$ & CLIP$\uparrow$ & FVD$\downarrow$ \\
\midrule
\multicolumn{10}{l}{\emph{pretrained prior (stage~2 after 1{,}250 steps)}} \\
random initialisation              & 0.1221 & 0.1244 & 0.1378 & 0.1253 & 13.66 & 0.8427 & 0.1662 & 0.9555 & 933.7 \\
pretrained initialisation          & \textbf{0.0901} & \textbf{0.0893} & \textbf{0.0908} & \textbf{0.0864} & \textbf{15.33} & \textbf{0.8620} & \textbf{0.1268} & \textbf{0.9707} & \textbf{601.6} \\
\midrule
\multicolumn{10}{l}{\emph{agentic training data (stage~1, same fine-tune)}} \\
collected clips only               & 0.0377 & 0.0408 & 0.0471 & 0.0463 & 19.41 & 0.9056 & 0.0767 & 0.9796 & 371.6 \\
+ \aniact                          & \textbf{0.0360} & \textbf{0.0391} & \textbf{0.0439} & \textbf{0.0442} & \textbf{19.48} & \textbf{0.9060} & \textbf{0.0758} & \textbf{0.9801} & \textbf{365.1} \\
\bottomrule
\end{tabular}
\end{table*}

\begin{figure*}[tp]
\centering
\includegraphics[width=\textwidth]{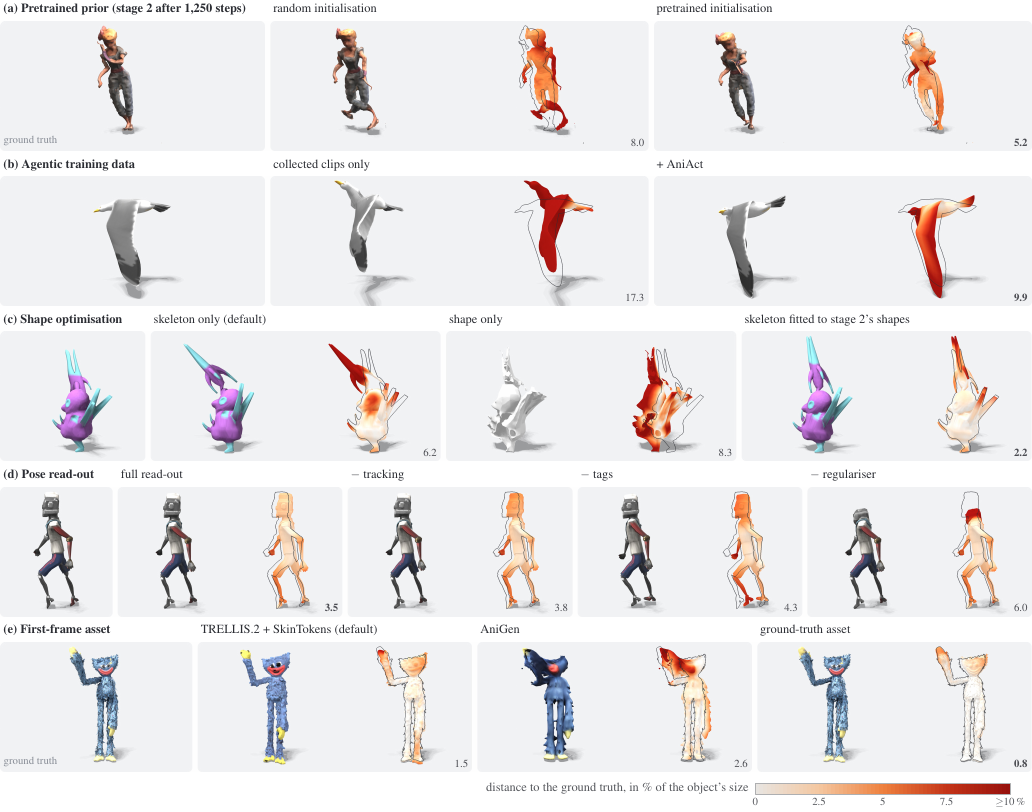}
\caption{\textbf{Qualitative ablations} of the pretrained prior and \aniact (\cref{tab:ablation}, a--b), shape optimisation (\cref{tab:supshapeopt}, c), pose read-out (\cref{tab:supablation}, d) and first-frame asset on MeshBench (\cref{tab:firstframe}, e).
Each example shows the frame with the greatest ground-truth motion from frame~0. Outputs are shown with the colours of their first-frame asset and as error maps, outlined by ground-truth silhouettes; mean errors are reported in \% of object size (best in bold).
Errors use vertex correspondence in (a, b, d) and nearest-surface distances in (c, e), where correspondence is unavailable.}%
\label{fig:supablqual}
\end{figure*}

\Cref{tab:supablmain} extends the ablations of \cref{tab:ablation} to individual input viewpoints and appearance metrics, with qualitative examples in~\cref{fig:supablqual}.

\paragraph{Pretrained prior.}
Without pretraining, CD-4D increases by $35$--$52\%$ across viewpoints, most notably from behind, and the worst view's error grows from $5\%$ to $13\%$ above the best view's. 
This suggests that the pretrained prior improves robustness across viewpoints.
It also improves appearance (FVD $602$ \vs $934$) and preserves object structure, as illustrated by the distorted legs without pretraining in \cref{fig:supablqual}a.

\paragraph{Agentic training data.}
Adding \aniact improves CD-4D from every viewpoint ($4$--$7\%$), suggesting benefits beyond particular camera angles. 
Appearance improves more modestly (FVD $365$ \vs $372$), with the added motion diversity benefiting geometric reconstruction more than visual fidelity. \Cref{fig:supablqual}b illustrates the geometric improvement through a more accurately recovered seagull wing downstroke.

\begin{table*}[t]
\caption{\textbf{Pose read-out ablation} on \bench. Each variant removes joint identity tags, temporal tracking or pose regularisation from the same generated samples. Bold marks the best per column.}%
\label{tab:supablation}
\centering\footnotesize
\setlength{\tabcolsep}{4pt}
\begin{tabular}{l cccc ccccc}
\toprule
& CD-3D$\downarrow$ & CD-4D$\downarrow$ & CD-M$\downarrow$ & MPJPE$\downarrow$ & PSNR$\uparrow$ & SSIM$\uparrow$ & LPIPS$\downarrow$ & CLIP$\uparrow$ & FVD$\downarrow$ \\
\midrule
\textbf{full read-out} & \textbf{0.0226} & \textbf{0.0408} & \textbf{0.0928} & \textbf{0.0364} & \textbf{19.48} & \textbf{0.9060} & \textbf{0.0758} & \textbf{0.9801} & \textbf{365.1} \\
\midrule
\quad $-$ tracking    & 0.0230 & 0.0413 & 0.0941 & 0.0368 & 19.36 & 0.9051 & 0.0768 & 0.9799 & 367.0 \\
\quad $-$ tags        & 0.0251 & 0.0449 & 0.1040 & 0.0432 & 19.31 & 0.9044 & 0.0796 & 0.9780 & 387.1 \\
\quad $-$ regulariser & 0.0231 & 0.0414 & 0.0951 & 0.0369 & 19.43 & 0.9058 & 0.0762 & 0.9795 & 380.4 \\
\bottomrule
\end{tabular}
\end{table*}

\subsection{Pose read-out}%
\label{sup:ablreadout}

The full read-out performs best across all metrics, with tags contributing most: removing them increases CD and MPJPE by $10$--$19\%$, as tracking errors can propagate across frames.
Tags identify most joints correctly in each frame, while tracking helps resolve ambiguities between nearby joints; removing tracking therefore causes only minor degradation.
Removing the regulariser affects CD-M most among geometric metrics (up $2.4\%$ on average, worsening on 42 of 50 clips) and FVD most among appearance metrics (up $4.2\%$). Both are sensitive to temporal inconsistencies: unstable joint rotations disrupt the vertex trajectories measured by CD-M and introduce motion artefacts in the rendered videos evaluated by FVD.
\Cref{fig:supablqual}d illustrates these effects: without regularisation, the android's head folds back over its shoulder ($6.0\%$ mean error \vs $3.5\%$); removing tags misplaces its feet ($4.3\%$), while removing tracking has much less visible effect ($3.8\%$).
Overall, reliable joint identities underpin pose recovery, with temporal tracking and regularisation providing complementary stability.

\subsection{Shape optimisation}%
\label{sup:shapeopt}

\begin{table*}[t]
\caption{\textbf{Shape optimisation ablation} on \bench, using the metrics of \cref{tab:main}. Each group compares skeletal read-out, independently decoded shapes and poses refined using those shapes, from identical model samples. Shape-only outputs lack temporal correspondence and input colours, so CD-M, MPJPE and appearance are not evaluated. Bold marks the best per group.}%
\label{tab:supshapeopt}
\centering\footnotesize
\setlength{\tabcolsep}{4pt}
\begin{tabular}{l cccc ccccc}
\toprule
& CD-3D$\downarrow$ & CD-4D$\downarrow$ & CD-M$\downarrow$ & MPJPE$\downarrow$ & PSNR$\uparrow$ & SSIM$\uparrow$ & LPIPS$\downarrow$ & CLIP$\uparrow$ & FVD$\downarrow$ \\
\midrule
\multicolumn{10}{l}{\emph{ground-truth first-frame mesh and rig}} \\
skeleton only (default)    & 0.0226 & 0.0408 & 0.0928 & 0.0364 & 19.48 & 0.9060 & 0.0758 & 0.9801 & 365.1 \\
shape only                 & 0.0264 & 0.0527 & ---    & ---    & ---   & ---    & ---    & ---    & ---   \\
fitted to stage~2's shapes & \textbf{0.0198} & \textbf{0.0378} & \textbf{0.0864} & \textbf{0.0355} & \textbf{19.75} & \textbf{0.9088} & \textbf{0.0711} & \textbf{0.9823} & \textbf{333.6} \\
\midrule
\multicolumn{10}{l}{\emph{first-frame mesh from TRELLIS.2~\cite{trellis2} and rig from SkinTokens~\cite{skintokens}}} \\
skeleton only (default)    & 0.0532 & 0.0764 & 0.1422 & 0.0513 & 15.55 & 0.8653 & 0.1469 & 0.9381 & 819.9 \\
shape only                 & \textbf{0.0491} & 0.0809 & ---    & ---    & ---   & ---    & ---    & ---    & ---   \\
fitted to stage~2's shapes & 0.0517 & \textbf{0.0736} & \textbf{0.1354} & \textbf{0.0502} & \textbf{15.67} & \textbf{0.8666} & \textbf{0.1451} & \textbf{0.9394} & \textbf{810.4} \\
\bottomrule
\end{tabular}
\end{table*}

\Cref{tab:supshapeopt} compares three outputs from identical stage~2 samples:
\begin{itemize}[leftmargin=*,itemsep=2pt,topsep=2pt]
\item \textbf{Skeleton only (default):} the input mesh posed by the skeletal read-out (\cref{sec:readout}), without generated shape latents.
\item \textbf{Shape only:} independently decoded per-frame meshes at $64^3$ resolution, positioned using the skeleton-only bounding boxes.
\item \textbf{Fitted to stage~2's shapes:} skeletal poses refined against the decoded shapes (\cref{sec:shapeopt}) by optimising joint rotations and per-frame cube transforms, with root translation fixed. 
\end{itemize}

\paragraph{With ground-truth assets.}
Decoding the generated per-frame shapes directly gives a higher CD-3D ($17\%$) and CD-4D ($29\%$) than posing the input mesh, reflecting the limited resolution and lack of temporal correspondence of independently generated geometry. Yet fitting the skeletal pose to these shapes improves every metric, particularly CD-3D ($12\%$), while MPJPE decreases by only $2\%$, which suggests that the generated shapes help resolve part orientations that joint positions alone leave ambiguous, rather than substantially changing the joint locations. In \cref{fig:supablqual}c, for example, the skeletal read-out tilts the creature's head prongs, and shape optimisation restores their orientation. The input mesh thus provides the more reliable standalone geometry, while the generated per-frame shapes offer complementary cues for refining its pose.

\paragraph{With video-only input.}
Here the shape-only output has a lower CD-3D than the skeletal output ($0.0491$ \vs $0.0532$), likely because independently generated shapes can adapt to each video frame instead of inheriting the errors of the generated first-frame mesh and rig. Its higher CD-4D ($0.0809$ \vs $0.0764$), however, suggests that better per-frame geometry does not necessarily yield a more accurate 4D reconstruction. 
Shape optimisation draws on both, improving geometry, motion and appearance over the skeletal output while preserving the input mesh's topology and skeletal structure. 
Its gains are, however, smaller than with ground-truth assets, since pose refinement cannot fully correct errors in the initial geometry or rig. Similar improvements on MeshBench (\cref{tab:meshbench}) support its effectiveness across datasets. 

\subsection{First-frame mesh and skeleton}%
\label{sup:free}

\begin{table}[t]
\caption{\textbf{First-frame asset ablation} on MeshBench~\cite{mesh4d} over 6 frames, using the evaluation of \cref{tab:meshbench}. \method animates assets from TRELLIS.2~\cite{trellis2} and SkinTokens~\cite{skintokens} (default), AniGen~\cite{anigen}, or ground truth.}%
\label{tab:firstframe}
\centering\footnotesize
\setlength{\tabcolsep}{3.5pt}
\begin{tabular*}{\linewidth}{@{\extracolsep{\fill}} l cccc}
\toprule
 & CD-3D$\downarrow$ & CD-4D$\downarrow$ & CD-M$\downarrow$ & MPJPE$\downarrow$ \\
\midrule
\textbf{\method (ours)} & 0.0603 & 0.1122 & 0.1963 & 0.0528 \\
\method + AniGen~\cite{anigen} & 0.0821 & 0.1365 & 0.2246 & 0.0668 \\
\method + the ground truth & 0.0201 & 0.0746 & 0.1547 & 0.0323 \\
\bottomrule
\end{tabular*}
\end{table}

\Cref{tab:firstframe} evaluates the effect of the first-frame asset on MeshBench. Ground-truth geometry and rigging reduce every error relative to TRELLIS.2 and SkinTokens, particularly CD-3D ($67\%$), while replacing them with AniGen increases errors. This highlights the importance of initial asset quality and the flexibility of using generators other than the pretrained prior.
For example, in \cref{fig:supablqual}e, AniGen's asset merges the character's raised arm with its head, whereas TRELLIS.2 better preserves their separation; the corresponding surface errors are $2.6\%$, $1.5\%$ and $0.8\%$ for AniGen, TRELLIS.2 and ground-truth assets. 
This demonstrates the modularity of our framework: the asset generator and rigger need not match the pretrained prior, allowing \method to benefit from advances in asset generation.

\section{Limitations}%
\label{sup:limits}

\begin{figure*}[t]
\centering
\includegraphics[width=\textwidth]{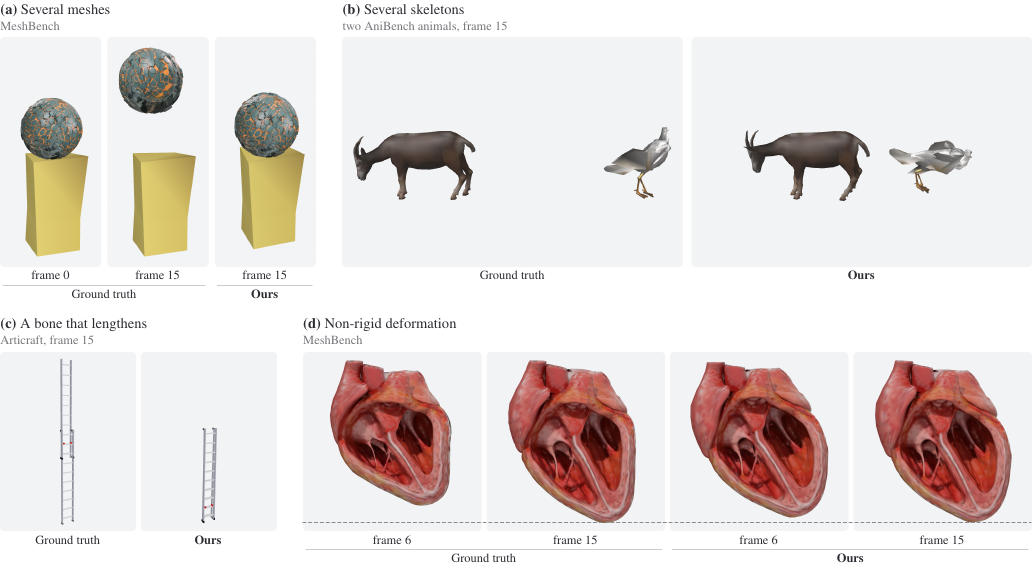}
\caption{\textbf{Limitations of \method.} Examples from AniBench, MeshBench~\cite{mesh4d} and Articraft~\cite{articraft}, using ground-truth first-frame assets. 
(a) An orb and pedestal share a single-bone rig and cannot move independently. 
(b) Two animals with separate skeletons cannot move independently. 
(c) Fixed bone lengths prevent a ladder from extending. 
(d) Skeletal motion cannot represent the heart's non-rigid deformation.}%
\label{fig:fail}
\end{figure*}



We illustrate several limitations of \method in \cref{fig:fail}.

\begin{itemize}
    \item \textbf{Multiple objects and skeletons.} \method animates a single kinematic tree, so separate objects or rigs cannot move independently (\cref{fig:fail}a,b). Supporting multiple kinematic trees and root tokens could address this.
    \item \textbf{Bones that change length.} Our skeletal representation fixes bone lengths, preventing motions such as the extending ladder in \cref{fig:fail}c. Predicting per-bone scaling 
    could support such motion.
    \item \textbf{Non-rigid deformation.}
    Skeletal motion cannot capture deformations such as the beating heart in \cref{fig:fail}d. Residual vertex deformations could complement it.
    \item \textbf{Long videos.} Long videos can be processed in consecutive 16-frame windows, but pose errors and skinning distortions may accumulate.
    Training on longer or variable-length windows could help.
\end{itemize}

\end{document}